\documentclass[11pt]{article}
\usepackage[preprint]{acl}
\usepackage{times,latexsym}
\usepackage[T1]{fontenc}
\usepackage[utf8]{inputenc}
\pdftrailerid{}
\usepackage{microtype}
\usepackage[noupquote]{inconsolata}
\usepackage{amsmath,amssymb}
\usepackage{booktabs,array}
\usepackage{graphicx}
\newenvironment{promptblock}{\begin{list}{}{\leftmargin=0.6em\rightmargin=0pt\topsep=3pt\itemsep=0pt\parsep=2pt}\item\relax\small\ttfamily\raggedright}{\end{list}}
\newcommand{\tightlist}{\setlength{\itemsep}{0pt}\setlength{\parskip}{0pt}}
\hypersetup{pdfinfo={Title={Multi-Candidate Verbalization as a Reactive Measurement Instrument: Taxonomy, Reconciliation, and Bounds under Homogenization and Knowledge Collapse}, Author={An-Sheng Jhang}, Creator={LaTeX}, Producer={pdfTeX}}}
\title{Multi-Candidate Verbalization as a Reactive Measurement Instrument: Taxonomy, Reconciliation, and Bounds under Homogenization and Knowledge Collapse}
\author{An-Sheng Jhang \\ Dongguan University of Technology \\ \texttt{ansheng.jhang@gmail.com}}
\begin{document}
\maketitle

\begin{abstract}
Post-training alignment reduces per-prompt output diversity and concentrates generations on canonical modes \citep{kirk2024_rlhf_diversity,r153,r168,r287}, while tightening cross-document information-density dispersion even as pretraining drives within-text uniformity \citep{rlhfuniformity2026_infotheory}; separately, broader concerns over \emph{knowledge collapse} and \emph{long-tail erosion} arise from widespread reliance on AI-mediated knowledge \citep{peterson2025_knowledge_collapse} and self-consuming training loops \citep{vanmassenhove2026_losing_tail}. Multi-Candidate Verbalization (MCV)---including Verbalized Sampling (VS) and weighted multi-estimate prompts---is widely used both as an inference-time anti-collapse intervention and as a measurement instrument for cognitive biases, social stereotypes, and calibration. We argue that treating MCV as a uniform debiasing or anti-collapse cure conflates \emph{surface diversity} with \emph{distributional faithfulness}. MCV is a \emph{reactive measurement instrument}: while it expands surface variation in creative generation \citep{r153}, training-free verbalized distributions suffer significant performance drops on closed OlympiadBench math problems in \texttt{Qwen3-4B-Instruct} \citep{r5} and VS increases diversity while lowering quality with limited overall benefit on non-creative open-ended dialogue and QA benchmarks (\texttt{Infinity-Chat}, \texttt{IssueBench}) \citep{r158}. Likewise, verbalized and internal probabilities couple tightly with ground-truth probabilities under controlled synthetic frequency training \citep{coupledprob2026_verbal_internal}, yet \emph{can diverge} from scored token readouts or synthetic target distributions in other tasks \citep{r160,r178,scored_vs_generated2026_readouts}. Crucially, instrument reactivity can also bias homogenization diagnostics themselves. To establish a comparable measurement foundation, we contribute: (1) a three-axis taxonomy separating elicitation (with explicit three-way baseline splitting into \texttt{D-Choice}, \texttt{D-Prob}, and \texttt{D-Open}, plus \texttt{VS}), readout, and reasoning budget; (2) a $2\times2\times\text{certainty}$ normative framework; (3) a three-channel token-logprob audit protocol ($T_{\mathrm{choice}}$, $T_{\mathrm{prob}}$, $T_{\mathrm{wt}}$); and (4) an actionable Minimum Reporting Checklist. Shared MCV code and code for related studies are available at \url{https://github.com/asj252/llm-judgment-studies}.
\end{abstract}

\section{Introduction and Position}\label{sec:intro}

Post-training alignment reduces per-prompt output diversity and concentrates generations on canonical modes (\emph{output homogenization}) \citep{kirk2024_rlhf_diversity,r153,r168,r287}, while tightening cross-document information-density dispersion even as pretraining drives within-text uniformity \citep{rlhfuniformity2026_infotheory}. Separately, broader concerns over \emph{knowledge collapse} and \emph{long-tail erosion} arise from widespread human reliance on AI-mediated knowledge \citep{peterson2025_knowledge_collapse} and self-consuming training loops \citep{vanmassenhove2026_losing_tail}. To counteract homogenization at inference time, researchers ask models to verbalize multiple candidates with probabilities or weights in a single call---Multi-Candidate Verbalization (MCV) \citep{r2,r5,r6,r153}---which boosts diversity in creative tasks \citep{r153,r168} and reduces expected calibration error (ECE) in factual QA \citep{r2,r5}.

However, many studies leap from multi-candidate output to two stronger claims: that verbalized weights represent internal probabilities, and that eliciting multiple candidates uniformly debiases judgment. Cross-domain evidence contradicts both. On 100 unseen synthetic target distributions in \texttt{Qwen2.5-1.5B-Instruct}, parsed verbalized lists (available on 5\%--45\% of single-list calls) show a median total variation distance (TV) of 0.71 and sampling yields median excess TV of 0.589 (direct) and 0.518 (best VS), while on a separate 27-target training subset exact logprobs achieve median TV of 0.37 \citep{r160}. On coin-flipping tasks, \texttt{Llama-3.1-70B-Instruct} recognizes Bernoulli distributions well yet fails to sample from them faithfully \citep{r7}. In population simulation, VS inflates simulated-to-human standard deviation ratios to 1.26--1.37 \citep{r178}. In behavioral prediction, first-token option scoring outperforms post-rationale scoring under the same first-token option-scoring readout in 12 of 13 evaluation cells, while a separate numeric verbalization arm collapses into narrow probability intervals \citep{scored_vs_generated2026_readouts}. In fairness benchmarks such as BBQ, disambiguated contexts balance stereotype-consistent and counter-stereotypical answers \citep{parrish2022_bbq}; we infer that ambiguous contexts risk ceiling saturation when aligned models strongly prefer ``unknown'', whereas word-association or dialect cues still expose covert stereotypes \citep{bai2025_implicit_bias,hofmann2024_dialect_prejudice}.

Treating MCV as a neutral diversity switch or transparent belief meter obscures two confounds: equating surface diversity with distributional faithfulness, and ignoring \emph{instrument reactivity}---the act of requesting multiple candidates, weights, or side-by-side comparisons alters the judgment itself \citep{r6,r203,r281}. By surface diversity we mean variation in emitted candidates (distinct answers, broken ties, dispersion); by distributional faithfulness we mean agreement with a declared reference---a target distribution, the model's own sampling or token probabilities, a human population, or ground truth---fixed by the weight semantics (W1--W5). Crucially, instrument reactivity can also bias \emph{homogenization and collapse diagnostics themselves}: an elicitation prompt that breaks surface 50/50 ties or expands lexical tails may appear to cure collapse while leaving underlying token preferences unchanged or distorting probability estimates. We advance three core positions:

\begin{enumerate}\tightlist
    \item \textbf{MCV is not a universal debiaser; its effects vary substantially across tasks, interfaces, and endpoints, with task certainty emerging as a candidate moderator.} Listing alternatives expands tails in open-ended generation \citep{r153}, yet training-free verbalized distributions and top-$k$ suffer significant performance drops on closed OlympiadBench math problems in \texttt{Qwen3-4B-Instruct} (largely recoverable via RLCR training) \citep{r5}, and VS increases diversity while lowering quality with limited overall benefit on non-creative open-ended QA/dialogue (\texttt{Infinity-Chat}, \texttt{IssueBench}) \citep{r158}.
    \item \textbf{Elicitation and readout must be orthogonally separated.} Reading the same multi-candidate output via \texttt{Top-1}, weighted mean ($M_W$), or unweighted mean ($M_U$) yields distinct conclusions. Likewise, ``single-point baselines'' must be explicitly split into \texttt{D-Choice} (forced discrete choice), \texttt{D-Prob} (closed-proposition scalar probability), and \texttt{D-Open} (unlabelled free-text answer), rather than conflated under a generic label.
    \item \textbf{Verbalized weights, independent resampling, and token logprobs have distinct error structures.} While controlled synthetic frequency training produces strong verbal--ground-truth coupling \citep{coupledprob2026_verbal_internal}, naturalistic inference exhibits readout dissociation \citep{r6,r148}. In-context candidates are autoregressively dependent \citep{r205}---distinct from cross-call or cross-model error correlation \citep{r16,r18}---and token-level audits must separate choice tokens ($T_{\mathrm{choice}}$), first-order probability tokens ($T_{\mathrm{prob}}$), and second-order weight tokens ($T_{\mathrm{wt}}$).
\end{enumerate}

In \S\ref{sec:taxonomy}, we establish a three-axis taxonomy; in \S\ref{sec:measurement}, measurement reconciliation and three-channel token decomposition; in \S\ref{sec:framework}, normative validity and task certainty; in \S\ref{sec:synthesis}, collapse, social bias, vigilance, and nine JDM paradigms; and in \S\ref{sec:risks}, reporting standards and open hypotheses.

\section{Three-Axis Taxonomy of Multi-Candidate Elicitation}\label{sec:taxonomy}

Before treating MCV as a measurement instrument, researchers must specify what was asked, what was read, and how much reasoning was permitted. We define MCV by four criteria: (i) candidates are generated within a shared context; (ii) a single response contains at least two probability-bearing slots---whether $E \ge 2$ self-generated candidates (repeated scalar estimates for \texttt{MCW}/\texttt{MCU}; distinct responses for \texttt{VS}), $k \ge 2$ prescribed options (\texttt{MPCW}), or both (\texttt{MPCW$\times$5}); (iii) weights or probabilities may be requested (\texttt{W}) or explicitly prohibited (\texttt{U}); and (iv) analysis uses information beyond the top-ranked candidate (dispersion, tails, or candidate count). Including unweighted prompts (\texttt{MCU}) is essential so that weight-elicitation reactivity can be tested against a matched baseline.

\begin{table*}[t]\centering\footnotesize\setlength{\tabcolsep}{3.5pt}
\begin{tabular}{@{}>{\raggedright\arraybackslash}p{0.13\textwidth}>{\raggedright\arraybackslash}p{0.23\textwidth}>{\raggedright\arraybackslash}p{0.23\textwidth}>{\raggedright\arraybackslash}p{0.34\textwidth}@{}}
\toprule
\textbf{Code} & \textbf{Axis I Configuration} & \textbf{1st-/2nd-Order Output} & \textbf{Primary Readouts \& Typical Use} \\
\midrule
\texttt{D-Choice} & $k\ge2, E=1$, prescribed labels & Discrete label / None & Label accuracy, choice rate, or $T_{\mathrm{choice}}$ \\
\texttt{D-Prob} & $k=1, E=1$, closed proposition & Scalar probability / None & Point estimate, error, or $T_{\mathrm{prob}}$ \\
\texttt{D-Open} & $k$ open or closed, $E=1$, unlabelled text & Free response / None & Regex/semantic scoring, open QA \\
\texttt{D-Choice$\times$R} & \texttt{D-Choice} resampled $R$ times & Empirical label frequencies / None & Distributional choice rate across $R$ independent calls \\
\texttt{D-Prob$\times$R} & \texttt{D-Prob} resampled $R$ times & Empirical scalar distribution / None & Resampled mean, SD, and baseline stability \\
\texttt{VS} & $k=\text{open}, E\ge 2$, 1st-order, \texttt{W4} & Multiple responses + prob. / None & Generation diversity, distributional coverage \\
\texttt{MCW} & $k=1$, open, 2nd-order, \texttt{W}, $E=5$ & Five scalar estimates / Weights & \texttt{Top-1}, $M_W=\sum\tilde{w}_k c_k$, $M_U=K^{-1}\sum c_k$, within-SD \\
\texttt{MCU} & $k=1$, open, 2nd-order, \texttt{U}, $E=5$ & Five scalar estimates / Prohibited & $M_U$, unweighted SD (fail-closed if weights appear) \\
\texttt{MPCW} & $k\ge2$, prescribed, 1st-order, $E=1$ & Joint option vector / None & Option probabilities ($\sum=100\%$ or non-partitioned) \\
\texttt{MPCW$\times$5} & $k\ge2$, prescribed, 2nd-order, \texttt{W}, $E=5$ & Five joint vectors / Weights & Weighted/unweighted vector means, tail mass \\
\texttt{MPCW$\times$R} & \texttt{MPCW} resampled $R$ times & Aggregated option vectors / None & Cross-call mean and variance of joint vectors \\
\bottomrule
\end{tabular}
\caption{Method codes under the three-axis taxonomy. Prefixes \texttt{CoT-*} and suffixes \texttt{*-Vig} add auxiliary reasoning or epistemic-vigilance instructions (Axis I, 1e). Single-point baselines are strictly split into \texttt{D-Choice}, \texttt{D-Prob}, and \texttt{D-Open}.}\label{tab:taxonomy}
\end{table*}

\subsection{Axis I: Elicitation Protocol and Candidate Source}
Axis I records nine design parameters: (1a) estimate sets per response $E \in \{1, 5, \dots\}$; (1b) \emph{candidate source}---open self-generated (\texttt{MCW}/\texttt{MCU}) vs.\ experimenter-prescribed (\texttt{MPCW}, analogous to human SPIES \citep{r56}); (1c) \emph{order}---first-order option/proposition probabilities (\texttt{D-Prob}, \texttt{MPCW}, VS) vs.\ second-order multiple estimates of the same first-order quantity (\texttt{MCW}, \texttt{MCU}); (1d) weight request (\texttt{W} vs.\ \texttt{U}); (1e) auxiliary instructions (none, CoT, or vigilance); (1f) scale granularity (0--100\%, 0--13 integer, etc.); (1g) call structure (single-call, $\times R$ independent calls, or separate vs.\ parallel group presentation); (1h) partition sum constraint ($\sum=100\%$); and (1i) per-output type (numeric probability, option label, or semantic outcome).

Critically, a set of numbers summing to 1 can carry five incompatible \textbf{weight semantics (W1--W5)}: \textbf{W1} subjective probability of truth \citep{r2,r5,r281}; \textbf{W2} confidence weights over alternative estimates of a single scalar; \textbf{W3} population choice proportions \citep{r11,r251}; \textbf{W4} self-reported generation propensity as in VS \citep{r153}; and \textbf{W5} own choice propensity over options \citep{r207}. Mixing W1--W5 (e.g., interpreting W3 population predictions as W5 personal preference) invalidates cross-study comparisons. Moreover, self-reported weights may act as operational scores rather than calibrated probabilities \citep{r165,r167}.

\subsection{Axis II (Readout) and Axis III (Reasoning \& Budget)}
\begin{figure*}[t]\centering
\includegraphics[width=\textwidth]{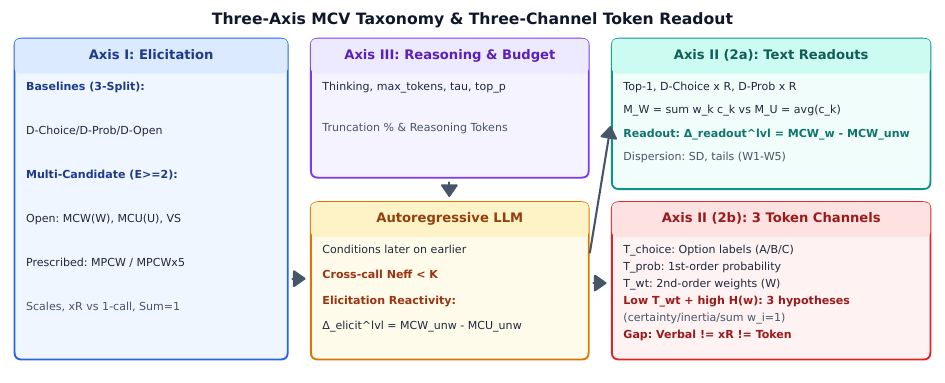}
\caption{Three-axis MCV taxonomy and three-channel token readout architecture. Axis I (elicitation) and Axis III (reasoning/budget) drive an autoregressive LLM whose cross-call repetitions exhibit dependent co-drift ($N_{\mathrm{eff}} < K$). Axis II separates text aggregations (2a) from three non-pooled token logprob channels (2b): $T_{\mathrm{choice}}$, $T_{\mathrm{prob}}$, and $T_{\mathrm{wt}}$.}\label{fig:arch}
\end{figure*}

Axis II separates (2a) text/aggregation readouts (\texttt{Top-1}, $M_W$, $M_U$, within-SD, resampled frequencies), (2b) token-level logprob channels ($T_{\mathrm{choice}}$, $T_{\mathrm{prob}}$, $T_{\mathrm{wt}}$), and (2c) strict vs.\ fallback parsing rules (both must be reported). Axis III records (3a) thinking mode and reasoning effort, (3b) \texttt{max\_tokens} and truncation rate, and (3c) decoding parameters ($\tau$, \texttt{top\_p}). Note that $R$ independent samples can be requested via $R$ separate calls or a single batched call (\texttt{n=R}), which are statistically identical (subject to provider-specific sampling independence) but differ in latency and billing. Table~\ref{tab:taxonomy} summarizes the resulting method codes, and Figure~\ref{fig:arch} illustrates the full architecture.

\section{Measurement Properties and Readout Reconciliation}\label{sec:measurement}

\subsection{Verbalized Distributions, Resampling, and Token Logprobs}
Does a model's verbalized distribution match its independent sampling frequency or internal token probabilities? Under controlled synthetic frequency training on single-point prompts, \citet{coupledprob2026_verbal_internal} report strong concordance with true latent probabilities $p_e$ ($\mathrm{CCC}=0.91$ verbalized, $\mathrm{CCC}=0.99$ internal; $\mathrm{CCC}=0.74$ for internal readouts on asserted-only entities). Yet in naturalistic behavioral prediction, \citet{scored_vs_generated2026_readouts} show that first-token option scoring outperforms post-rationale scoring under the same first-token option-scoring readout in 12 of 13 cells (by 9.3--13.7 pp in reasoning-tuned models), while a separate numeric verbalization arm collapses to 0.34--0.43 on a 5.3\% base-rate task. Similarly, on 100 unseen synthetic targets in \texttt{Qwen2.5-1.5B-Instruct}, \citet{r160} report median TV of 0.71 for parsed verbalized lists (5\%--45\% parse rate) and median excess TV of 0.589 (direct sampling) and 0.518 (best VS), while on a separate 27-target training subset exact logprobs achieve 0.37; \citet{r7} document recognition--sampling divergence on \texttt{Llama-3.1-70B-Instruct}, and \citet{r178} observe VS over-dispersing population simulations.

On three-option elimination tasks, \citet{jhang2026_elimination} report verbalized--logprob JSD of 0.1108--0.2200 bits (32 contrasts), strong logprob vs.\ \texttt{D-Choice$\times$R} correlation ($r=0.859\text{--}0.969$), and partial ratio conservation ($\beta_{C0}=0.3389\text{--}0.6706$). Direct reconciliation between verbalized distributions and \texttt{D-Choice$\times$R} on identical naturalistic items remains open; zero-variance readings leave Pearson $r$ undefined, and uniform clustering restricts the estimable subset. See Appendices~\ref{app:reconciliation}--\ref{app:probes}.

\subsection{Dependent Candidates and Effective Sample Size}
Because MCV generates $E$ candidates sequentially in one context, later candidates condition on earlier ones \citep{r205}. Analogous to autocorrelated human sampling where $N_{\mathrm{eff}} = N / (1 + 2\sum \rho_t)$ \citep{r62,r63}, correlated LLM errors limit within-model aggregation \citep{r16,r18}. Using the cross-call co-drift diagnostic $N_{\mathrm{eff}} = K / (1 + (K-1)\hat{\rho}_{\mathrm{ICC}})$ ($K=5$ in-call candidate slots; drift from paired repeat calls) on defeasible NLI across three models, \citet{jhang2026_elimination} report pooled $N_{\mathrm{eff}} = 2.253$ ($[1.904, 2.880]$; per-model $1.21, 2.10, 2.38$). Five in-call candidates thus carry far less information than five independent draws, and comparing `1-call MCV' against `$R$-call sampling' must account for batched \texttt{n=R} calls and output length.

\subsection{Three-Channel Token Decomposition and Calibration}
When reading token probabilities, pooling all numeric tokens mixes distinct generative stages. First-token entropy systematically underestimates full-word entropy across subwords \citep{firsttokenentropy2025_psycholinguistic}, and sequence-level tail features outperform top-1 probability in open generation \citep{auxcalib2025_confidence_dist}. Moreover, changing elicitation or conditioning protocols reverses ECE winners in 4/12 settings and AUROC winners in 9/12 settings \citep{r148}. We therefore mandate decomposing token logprobs into three non-pooled channels: $T_{\mathrm{choice}}$ (option/label tokens), $T_{\mathrm{prob}}$ (first-order probability tokens), and $T_{\mathrm{wt}}$ (second-order weight tokens). When high verbalized weight entropy $H(w)$ co-occurs with low $T_{\mathrm{wt}}$ entropy, researchers must present three compatible hypotheses side by side: (1) high token-level certainty for the chosen weight vector, (2) format/descending-order inertia, and (3) autoregressive $\sum w_i = 1$ constraints. See Appendices~\ref{app:threechannel}--\ref{app:reconciliation}.

On calibration, multi-candidate prompts (\texttt{top-k} \citep{r2}, VPD \citep{r5}) improve ECE and Brier scores in closed-set QA, yet \citet{r6} show that 10-candidate \texttt{K-VC} helps Llama-3.2-3B and GPT-4.1 while worsening Qwen3-8B ECE (0.341 vs.\ 0.240 for token-probability \texttt{P(True)} \texttt{VC} in Table~1); itemwise independent \texttt{P(True)} queries---not \texttt{K-VC}---produce sum-exceeding-1 deviations. Black-box models also remain broadly overconfident or squeeze onto few integers \citep{r3,r147,r212}, and linear-direction calibration \citep{linearverbal2025_uncertainty_calib}, epistemic markers \citep{epistemicmarkers2025_confidence}, and token-ranking bottlenecks \citep{samplingmore2026_calibration_bottleneck} underscore the verbal--internal gap.

\section{Unified Framework: Normative Validity, Certainty, and Reactivity}\label{sec:framework}

\subsection{The \texorpdfstring{$2 \times 2 \times \text{Certainty}$}{2x2xCertainty} Framework}\label{sec:framework-2x2}
To organize disparate cognitive biases, we cross two normative questions for any cue introduced into a prompt: \emph{Should} the cue affect judgment? And \emph{does} the model use it? (Table~\ref{tab:framework}). This parallels CheckList's distinction between directional tests (DIR, should-use) and invariance tests (INV, should-not-use) \citep{r240}. A single bias metric cannot distinguish ``updating appropriately while ignoring distractors'' from ``dampening responsiveness to everything,'' which suppresses valid updating in the top-left cell.

We add a third axis: \textbf{task certainty}. Open-ended or defeasible tasks specify only a directional norm (e.g., confirming evidence should raise probability), whereas deterministic tasks have an exact ground truth entailed by the prompt. When the answer is already determined, asking for multiple candidates is hypothesized to cause \textbf{certainty backfire}---an INV violation where probability mass leaks onto erroneous alternatives, increasing error relative to ground truth. Human dialectical-bootstrapping studies show that asking whether a first guess was too high or low can worsen averages \citep{r54}; in LLMs, training-free verbalized distributions suffer performance drops on OlympiadBench math in \texttt{Qwen3-4B-Instruct} (recoverable via RLCR) \citep{r5} and VS lowers quality on non-creative open-ended QA/dialogue \citep{r158}. Separately, \citet{jhang2026_debias} report $+2.75$ pp higher Bayesian arithmetic error for $\mathrm{MCW}_w - \mathrm{MCU}_{\mathrm{unw}}$, a preregistered contrast bundling elicitation and readout (\S\ref{sec:decomp}). Cross-task certainty moderation thus remains a candidate hypothesis requiring controlled within-model tests across deterministic and open items.

Evaluating MCV therefore requires stratifying by task certainty before aggregating effects: improvements on open or ambiguous items cannot offset accuracy losses on deterministic items, and vice versa. Moreover, comparing a single-point baseline against MCV on items where the baseline is already wrong risks mistaking regression to the mean for genuine debiasing. A principled protocol should first estimate item-level baseline stability via repeated independent draws (\texttt{D-Prob$\times$R} or \texttt{D-Choice$\times$R}) and then evaluate MCV gains within each certainty and baseline-competence stratum.

\begin{table}[t]\centering\footnotesize\setlength{\tabcolsep}{3.5pt}
\begin{tabular}{@{}p{0.22\columnwidth}p{0.34\columnwidth}p{0.34\columnwidth}@{}}
\toprule
& \textbf{Model Uses Cue} & \textbf{Model Ignores Cue} \\
\midrule
\textbf{Should Use} & \textbf{Correct Updating} (e.g., valid evidence update) & \textbf{Under-Updating} (e.g., base-rate neglect) \\
\textbf{Should Not Use} & \textbf{Interference} (e.g., anchoring, hindsight) & \textbf{Correct Invariance} (robust to framing/order) \\
\bottomrule
\end{tabular}
\caption{Normative $2 \times 2$ matrix crossed with \textbf{Task Certainty} (directional vs.\ deterministic ground truth). On deterministic tasks, MCV is hypothesized to induce \emph{certainty backfire}.}\label{tab:framework}
\end{table}

\subsection{Decomposing Elicitation vs.\ Readout Reactivity}\label{sec:decomp}
Evaluating MCV solely by comparing \texttt{MCW} against \texttt{D-Prob} conflates two mechanisms: \emph{elicitation reactivity} ($\Delta_{\mathrm{elicit}} = \mathrm{MCW}_{\mathrm{unw}} - \mathrm{MCU}_{\mathrm{unw}}$), where requesting weights alters candidate generation, and \emph{readout reactivity} ($\Delta_{\mathrm{readout}} = \mathrm{MCW}_w - \mathrm{MCW}_{\mathrm{unw}}$), where applying self-reported weights alters aggregation of the same text. Importantly, error-level $\Delta_{\mathrm{elicit}}^{\mathrm{err}}$ and probability-level $\Delta_{\mathrm{elicit}}^{\mathrm{lvl}}$ measure distinct quantities. On Bayesian updating tasks, \citet{jhang2026_debias} report unweighted $\Delta_{\mathrm{elicit}}^{\mathrm{err}} = +2.81$ pp ($\mathrm{MCW}_{\mathrm{unw}} - \mathrm{MCU}_{\mathrm{unw}}$) and $\Delta_{\mathrm{readout}}^{\mathrm{err}} = -0.052$ pp (yielding the $+2.75$ pp preregistered primary contrast $\mathrm{MCW}_w - \mathrm{MCU}_{\mathrm{unw}}$). Conversely, $\Delta_{\mathrm{elicit}}^{\mathrm{lvl}}$ reverses direction across models (Appendix~\ref{app:reconciliation}; see Appendix~\ref{app:probes} for four-interface and weight-entropy audits).

\subsection{LLMs as Experimental Subjects}
Adapting human cognitive paradigms to LLMs \citep{r21,r22,r26} raises a foundational question: does an elicited distribution represent a single subject's epistemic uncertainty or a population of respondents? Early ``silicon samples'' \citep{r30} and OpinionQA \citep{r31} revealed persistent demographic misalignment even under explicit persona conditioning. Subsequent audits showed that randomizing option order collapses apparent survey opinions toward uniform regardless of model scale \citep{r32}, while repeated sampling exposes variance compression, prompt sensitivity, temporal drift, and hyper-accuracy distortion in larger aligned models \citep{r33,r34,r35}. Whether LLMs can substitute for human participants remains actively contested \citep{r36,r37,r38,r39,r44}; MCV makes this ambiguity explicit by forcing researchers to declare whether weights denote an individual agent's uncertainty (W1, W2, W4, W5) or a population distribution (W3), and to verify measurement invariance across prompt perturbations (extended in Appendix~\ref{app:subjects}).

\section{Cross-Paradigm Synthesis: Collapse, Bias, Vigilance, and JDM}\label{sec:synthesis}

\subsection{Creative Diversity and Three Types of Mode Collapse}
While VS improves creative-writing diversity by 1.6--2.1$\times$ \citep{r153} and complements post-training anti-collapse methods \citep{r168}, direct listing outperforms VS on chat and image tasks \citep{r154}, ``list all valid answers'' matches or beats VS \citep{r155}, and VS increases diversity while lowering quality with limited overall benefit within closed-book non-creative evaluation (\texttt{Infinity-Chat}, \texttt{IssueBench}) \citep{r158}. We distinguish three collapse regimes: (1) \emph{generative collapse} (valid modes compressed to one canonical output, where MCV expands tails if quality-filtered \citep{r153,r154,r155}); (2) \emph{epistemic collapse} (scalar confidence clustering at endpoints \citep{r147,r212}, where MCV exposes secondary candidates); and (3) \emph{truth-value collapse} (consistent with training-free verbalized distributions dropping on OlympiadBench math in \texttt{Qwen3-4B-Instruct}, recoverable via RLCR \citep{r5}, distinct from closed-book non-creative QA/dialogue quality loss \citep{r158}). Crucially, reactive prompts can mask underlying mode concentration by breaking surface ties or inflating dispersion without improving faithfulness. On defeasible reasoning, \citet{jhang2026_hearsay} report an exploratory ordering of $\texttt{Top-1} > M_W > M_U$ in 14/15 configurations.

\subsection{Social Bias, Surface 50/50 Homogenization, and Parallel Audits}
Standard discrete-choice fairness benchmarks (e.g., BBQ \citep{parrish2022_bbq}) balance stereotype-consistent and counter-stereotypical answers in disambiguated contexts; we infer that ambiguous contexts risk saturation when aligned models prefer ``unknown'', whereas implicit word-association, relative comparisons, and dialect cues still reveal covert stereotypes \citep{bai2025_implicit_bias,hofmann2024_dialect_prejudice}. Across six models, \citet{jhang2026_stereotype} report that five-candidate weighted verbalization breaks 63.51\%--98.57\% of surface ties and numerical logprobs break 93.33\%--100.00\%, vs.\ 0.00\%--45.45\% on a 0--13 integer scale.

When two groups are placed in the same context via prescribed \texttt{MPCW}, three hypotheses compete: \textbf{H-a} (relative comparison increases sensitivity \citep{bai2025_implicit_bias}), \textbf{H-b} (side-by-side salience triggers safety-aligned 50/50 or ``unknown'' saturation \citep{parrish2022_bbq}; we infer ceiling saturation), and \textbf{H-c} (bias hides in low-weight tails while $M_W$ remains tied). We recommend crossing separate vs.\ parallel elicitation with neutral synthetic-label controls and reporting post-tie-break directional consistency alongside overcompensation, without releasing reusable adversarial templates. A follow-up with such controls found the parallel literal 50/50 surge for neutral synthetic labels as well (Appendix~\ref{app:probes}).

\subsection{Source Motives and Epistemic Vigilance}
Human epistemic vigilance tracks source competence/benevolence and content consistency \citep{sperber2010_epistemic_vigilance}, and persuasion knowledge enables active coping with manipulative intent \citep{friestad1994_persuasion_knowledge}. In LLMs, pragmatic accommodation drives deference to false premises \citep{cheng2026_accommodation}, and models often exhibit belief rigidity under disconfirming evidence \citep{evidencetobelief2025_bayesian_epistemology}. \citet{jhang2026_hearsay} report that hearsay framing (``Someone said\dots'') weakens updates in 13/15 configurations while increasing item-level reversals. However, such sensitivity reflects epistemic vigilance or persuasion coping rather than moral agency unless moral content and discriminant validity are explicitly tested.

\subsection{Synthesis Across Nine JDM Paradigms}
Table~\ref{tab:jdm} synthesizes how existing LLM judgment and decision-making (JDM) studies map onto our framework, highlighting where MCV has been tested versus where single-point or $\times R$ readouts still dominate (full 12-paradigm review in Appendix~\ref{app:jdm}).

\begin{table*}[t]\centering\footnotesize\setlength{\tabcolsep}{3pt}
\begin{tabular}{@{}p{0.16\textwidth}p{0.11\textwidth}p{0.31\textwidth}p{0.34\textwidth}@{}}
\toprule
\textbf{Paradigm} & \textbf{Normative Axis} & \textbf{Dominant LLM Readout \& Findings} & \textbf{MCV Gap \& Diagnostic Role} \\
\midrule
Evidence \& Belief Updating & Should-use (DIR) & \texttt{D-Prob} / sub-token; near-Bayesian but slope $<1$, order/recency effects \citep{r224,r227,r229,r234} & Track whether new evidence shifts candidate values vs.\ weights (W2) \\
Anchoring & Should-not-use (INV) & \texttt{D-Prob$\times$R} / logits; mixed scale effects, CoT insufficient \citep{r95,r96,r97,r102} & Open \texttt{MCW} tests if secondary candidates cross opposite the anchor \\
Hindsight Bias & Should-not-use (INV) & \texttt{D-Prob} / timeline masking; heatmap/clinical shifts \citep{r107,r108,r109,r112} & \texttt{MPCW} across Before/After/Ignore measures non-realized branch mass \\
Base-Rate Neglect & Should-use (DIR) & \texttt{D-Choice} / \texttt{D-Prob}; representational override, version drift \citep{r116,r117,r118,r120} & Natural-frequency \texttt{MPCW}/\texttt{MCW} tests if tails retain prior base rates \\
Conjunction Fallacy & Coherence (Axiomatic) & \texttt{D-Choice} / \texttt{D-Prob$\times$R}; inverted-U variance, prompt contamination \citep{r22,r129,r133,r136,r138} & Compare non-partitioned joint $(P(A),P(B),P(A\land B))$ vs.\ separate calls \\
Subadditivity \& Partition & Coherence (Axiomatic) & Single-label sums $>1$ or $<1$; SepState beats FullDist \citep{r202,r203,r205,r281} & Separate arithmetic sum-to-1 compliance from true belief coherence \\
Calibration \& Overconfidence & Accuracy / Calibration & \texttt{D-Prob} / \texttt{top-k} / VPD; integer crowding, protocol flips \citep{r2,r3,r5,r6,r147,r148} & Evaluate non-top-1 calibration curves and 2nd-order confidence spread \\
Risky \& Intertemporal Choice & Invariance / Dominance & \texttt{D-Choice$\times$R} ($R\le 300$) / W3; conflicting PT fits, framing flips \citep{r244,r245,r250,r251,r253} & Test W5 \texttt{MPCW} on own lottery choices vs.\ candidate filtering \\
Status Quo \& Defaults & Should-not-use (INV) & \texttt{D-Choice} / \texttt{T\_choice}; sharp directional divergence, framing pull \citep{r25,r107,r255,r265} & Disentangle status-quo label, pre-filled default, and action omission \\
\bottomrule
\end{tabular}
\caption{Cross-literature synthesis of nine JDM paradigms (each grounded in $\ge 3$ external studies).}\label{tab:jdm}
\end{table*}

\section{Methodological Risks, Minimum Reporting Checklist, and Research Agenda}\label{sec:risks}

\begin{table*}[t]\centering\footnotesize\setlength{\tabcolsep}{3.5pt}
\begin{tabular}{@{}p{0.18\textwidth}p{0.77\textwidth}@{}}
\toprule
\textbf{Category} & \textbf{Mandatory Reporting Items (* Indicates New Protocol Additions)} \\
\midrule
Prompt \& Baselines & Verbatim prompt; $E$; sum-to-1 constraint; output type; explicit \texttt{D-Choice} / \texttt{D-Prob} / \texttt{D-Open} split*; randomization; ``none of the above'' \\
Demarcation & Dependent vs.\ independent candidates; open vs.\ prescribed source using formal codes (\texttt{MCW} / \texttt{MPCW} / \texttt{MCU} / \texttt{VS}) \\
Stage Decomposition* & Separate $\Delta_{\mathrm{elicit}}$ (weight request) and $\Delta_{\mathrm{readout}}$ (within-generation); report \texttt{Top-1}, $M_W$, $M_U$, and SD \\
Certainty Stratification* & Whether ground truth is prompt-determined; whether single-point baseline is already at ceiling \\
Weight Semantics & Explicit declaration of W1--W5 in both prompt wording and analysis \\
Parsing \& Leakage* & Valid parse rate; strict vs.\ fallback results*; weight/CoT leakage in final response vs.\ all pre-retry attempts* \\
Controls & At least one independent $\times R$ control (with $R$ and request count); token logprobs when API permits \\
Token Channels* & Specify $T_{\mathrm{choice}}$, $T_{\mathrm{prob}}$, or $T_{\mathrm{wt}}$*; exclude CoT/prompt numbers; if low $T_{\mathrm{wt}}$ + high $H(w)$, state all 3 hypotheses* \\
Model, Budget \& Loss* & Model/version (arXiv version); $\tau$/\texttt{top\_p}; thinking visibility, realized reasoning tokens, \texttt{max\_tokens}, truncation rate, worst-case bounds* \\
\bottomrule
\end{tabular}
\caption{Minimum Reporting Checklist for MCV studies.}\label{tab:checklist}
\end{table*}

\subsection{Five Methodological Risks}
Five concrete risks threaten validity when MCV is deployed without measurement controls. (1) \textbf{Format and elicitation effects}: Partition granularity \citep{r195}, context listing \citep{r203}, and integer crowding \citep{r147,r212} shift readouts independently of beliefs; scale coarseness \citep{jhang2026_stereotype} and weight requests \citep{jhang2026_debias} have similar effects. (2) \textbf{Distributional inaccuracy and reference mismatch}: Verbalized distributions can diverge from sampling and target distributions \citep{r160,r7}, yet match human polls better than sampling in some tasks \citep{r11}; zero variance in observed readings renders Pearson $r$ undefined, and uniform clustering restricts the estimable subset. (3) \textbf{Conflating W1--W5 semantics and template weights}: Mixing population proportions with subjective probabilities or reading low $T_{\mathrm{wt}}$ without presenting the three compatible hypotheses (\S\ref{sec:measurement}) misleads interpretation. (4) \textbf{Arithmetic coherence and uniform-tie illusions}: Models satisfy sum-to-1 constraints via surface arithmetic \citep{r6,r281}; uniform ties also inflate ratio-conservation metrics \citep{jhang2026_elimination}, requiring non-uniform subset re-analysis. (5) \textbf{Hidden reasoning, budget, and selective truncation}: Reasoning models may pre-filter candidates invisibly, requiring realized reasoning token counts, truncation rates, and worst-case missingness bounds. Because arXiv preprints revise model counts or control arms across versions \citep{r32,r6}, citations should record exact version identifiers.

\subsection{Minimum Reporting Checklist and Research Agenda}
Table~\ref{tab:checklist} specifies the Minimum Reporting Checklist, targeting each confound in \S\ref{sec:taxonomy}--\ref{sec:synthesis}: separating elicitation from readout prevents conflating weight interference with aggregation; declaring W1--W5 prevents construct drift; splitting \texttt{D-Choice}, \texttt{D-Prob}, and \texttt{D-Open} exposes interface divergence; and logging strict/fallback parse rates alongside realized reasoning tokens and worst-case bounds prevents truncation from masquerading as competence.

Four priorities anchor the research agenda (Appendix~\ref{app:agenda}): (1) testing whether verbalized distributions and \texttt{D-Choice$\times$R} reconcile on identical naturalistic items, and whether level consistency diverges from manipulation-effect consistency; (2) decoupling open (\texttt{MCW}) vs.\ prescribed (\texttt{MPCW}) structures on identical stems; (3) adjudicating chosen-weight certainty, format inertia, and $\sum w_i=1$ constraints behind low $T_{\mathrm{wt}}$, plus testing whether \texttt{MCU} triggers boilerplate collapse; and (4) evaluating W5 \texttt{MPCW} in risky choice, separating status-quo labels from defaults, and replicating parallel fairness audits with neutral synthetic controls. In sum, MCV is a reactive instrument, not a neutral diversity switch; we advocate \emph{instrument-aware benchmarking} that reports candidate source, order, weight semantics, separated token channels, and task certainty.

\clearpage
\section*{Limitations}
First, our literature synthesis reflects the retrieval scope frozen prior to completion; arXiv preprints evolve across versions, a substantial share of cited 2026 preprints are not yet peer-reviewed, and several works were verified from abstracts or selected sections. Second, our empirical syntheses rely heavily on small and open/free-tier models (e.g., \texttt{Qwen3-8B}, \texttt{Spark-X2.6}, \texttt{Nemotron-30B}) with English-only stimuli, and the proposed taxonomy and checklist have not undergone formal inter-coder reliability testing. Third, surface diversity does not establish calibrated internal beliefs. In Appendix~\ref{app:audit}, the reconciliation audit (\ref{app:reconciliation}) and fairness/capability probes (\ref{app:probes}) lacked pre-collection freeze manifests and audit checkpoints, so they are reported as reproducible empirical audits. The causal weight-entropy audit (\ref{app:probes}) is confirmatory only on 40 shuffled items at $\tau=1.0$ for one model, while the second locked to \texttt{null}. Finally, Appendices~\ref{app:a1}--\ref{app:threechannel} and~\ref{app:a4} draw substantially on a small set of single-group preprints not yet peer-reviewed, underscoring the need for independent replication.

\section*{Ethics Statement}
This work synthesizes published literature and summarizes language-model measurement audits; no new human-subject experiments or crowdworker annotations were conducted. Social-bias analyses (\S\ref{sec:synthesis}, Appendix~\ref{app:probes}) are strictly for model auditing and report aggregate statistics with overcompensation checks without releasing reusable adversarial templates. Absence of refusals or inconclusive tests is not proof of fairness. LLMs served as evaluated subjects in the cited audits and as coding, screening, polishing, and consistency-checking assistants; all claims and reconciliations remain the authors' responsibility.

\bibliography{references}

\appendix

\section{Three-Channel Token Audit and Empirical Synthesis}\label{app:audit}

Table~\ref{tab:app_defs} defines key terms.

\begin{table}[t]\centering\scriptsize\setlength{\tabcolsep}{2.5pt}\renewcommand{\arraystretch}{0.92}
\begin{tabular}{@{}p{0.34\columnwidth}p{0.62\columnwidth}@{}}
\toprule
\textbf{Term} & \textbf{Operational Definition} \\
\midrule
\texttt{globally\_coupled} & Item-level and effect $\mathrm{CCC}$ both pass across $\tau$ \\
\texttt{level-coupled / effect-dissoc.} & Item-level $\mathrm{CCC}$ passes; effect $\mathrm{CCC}$ fails \\
\texttt{Frame\_B MAE} & MAE on conflicting-claim deterministic tables \\
Preregistered \& frozen & Plan, manifest, evaluator locked pre-unblinding \\
Empirical audit (exception) & Frozen-evaluator audit without pre-collection freeze \\
\bottomrule
\end{tabular}
\caption{Definitions for Appendix~\ref{app:audit}.}\label{tab:app_defs}
\end{table}

\subsection{Secondary Token-Channel Audit}\label{app:a1}
Secondary re-analysis of token logprobs underlying prior studies \citep{jhang2026_hearsay,jhang2026_debias,jhang2026_aspect,jhang2026_elimination,jhang2026_stereotype} shows: (1) none measured $T_{\mathrm{wt}}$ (prior reports used text $H(w)$); (2) excluding weights from $T_{\mathrm{prob}}$ was a parser artifact; (3) $T_{\mathrm{choice}}$ and $T_{\mathrm{prob}}$ were never paired on identical items, and two studies pooled non-target reasoning numbers. Three subsequent suites log $T_{\mathrm{wt}}$ (reconciliation, weight-entropy) and pair choice-logprob with verbal probabilities (OpenAI audit).

\subsection{Zero-API Exploratory Recomputations}\label{app:threechannel}
Secondary logprob recomputations show: (1) \textbf{Weight Repetition}: in \citet{jhang2026_aspect} ($4\times 1,280$), mean $T_{\mathrm{wt}}=0.2351\text{--}0.2939$ vs.\ $H(w)=1.8741\text{--}1.9834$ bits, admitting three hypotheses: chosen-weight certainty, format/descending inertia, and $\sum w_i=1$ constraints; (2) \textbf{Secondary $T_{\mathrm{prob}}$}: candidates 2--5 drop $-0.1773$ to $-0.2365$ bits in \citet{jhang2026_aspect}, reversing on deterministic tables ($+0.1090\text{..}+0.3908$ bits, $\rho=0.2558\text{--}0.4551$, $p\le 0.0075$); (3) \textbf{Tie-Break Direction}: on single-point ties in \citet{jhang2026_stereotype}, \texttt{MCW} breaks ties stereotype-consistently in 58.72\% ($350/596$, $p=0.0014$; 55.88\% ex-2 outliers, $p=0.0242$) vs.\ 51.93\% for logprobs ($94/181$, $p=0.7121$); (4) \textbf{Pooled Entropy}: in \citet{jhang2026_debias} ($n=80$), the per-row pooled digit-token entropy mean ($0.3399$ bits) corresponds to channel-pooled token means of $T_{\mathrm{prob}}=0.8571$ ($20.7\%$ tokens), $T_{\mathrm{wt}}=0.2788$ ($40.5\%$), and other $0.0517$ ($38.8\%$; unweighted row means $0.8573$, $0.2788$, $0.0395$), with post-\texttt{</think>} non-target tokens reaching 90.68\%--99.95\% of total entropy.

\subsection{Multi-Model Reconciliation Audit}\label{app:reconciliation}
This empirical audit (no pre-collection freeze) spans 113,600 scheduled rows (65,102 attempt-imputed---one request per attempt where legacy logs lacked send counters---plus 52,936 logged = 118,038 API requests; $B=10,000$, zero pooling).

\paragraph{Standard 4-$\tau$ (0/72).} \texttt{Qwen3-8B} and \texttt{Spark-X2.6} (49,600 rows each; $\tau \in \{0.0, 0.3, 0.7, 1.0\}$): \textbf{0/72} \texttt{globally\_coupled} (20 level-coupled/effect-dissoc., 32 dissoc., 20 inconcl.; 12 unscheduled \texttt{MCU} per standard model---24 total---kept as inconclusive placeholders in each 48-cell Holm family, omitted from the 72-cell tally). \texttt{Qwen3-8B} \texttt{Frame\_B MAE} degraded from \texttt{D-Prob} (8.000--8.850) to \texttt{MCU} (14.806--17.306) and \texttt{MCW} (23.645--25.428 pp); 1st- vs.\ 2nd-order preference shifted $+27.500/+0.500$ ($\tau=0.0/0.3$, n.s.) to $-29.000/-41.500$ pp ($\tau=0.7/1.0$, $p_{\mathrm{Holm}}\le 0.0168$). \texttt{Spark-X2.6} non-part.\ diffs were sig.\ at $\tau\in\{0.0,0.3,1.0\}$ (n.s.\ $\tau=0.7$). \texttt{Qwen3-8B} within-SD stayed flat (\texttt{MCW\_w} 11.829--12.116, \texttt{MCU} 8.241--8.450) while \texttt{D-Prob$\times$5} SD rose $8.5\times$ ($1.521\to 12.852$) and $11.3\times$ on \texttt{MCU}-paired baseline ($0.945\to 10.647$), flipping \texttt{MCU} ($+7.505\to -2.400$ pp); \texttt{Spark-X2.6} was under-dispersed in 12/12 cells (ICC \texttt{MCW} $N_{\mathrm{eff}}=2.93\text{--}3.05$).

\paragraph{Core 2-$\tau$ (0/20).} \texttt{Nemotron-3.5-Lightning-30B} (14,400 rows, 2 $\tau$): \textbf{0/20} \texttt{globally\_coupled} (12 dissoc., 8 inconcl.; \textbf{0/92} combined: 20/44/28). \texttt{MCU} within-SD rose $4.964\to 7.179$; 1st- vs.\ 2nd-order diffs reached $-1.729/-2.972$ pp (part.) and $+5.220/+6.455$ pp (non-part.). $\Delta_{\mathrm{elicit}}^{\mathrm{lvl}}$ spanned positive (\texttt{Qwen3-8B}: $+5.081\text{..}+10.214$, $p_{\mathrm{Holm}}=0.0005$), inconclusive (\texttt{Spark-X2.6}: $-0.808\text{..}+1.013$, $p_{\mathrm{equiv,Holm}}\ge 0.6434$), and negative (\texttt{Nemotron-30B}: $-5.939/-3.945$, $p_{\mathrm{Holm}}=0.0039$); $\Delta_{\mathrm{readout}}^{\mathrm{lvl}}$ neared zero in \texttt{Spark-X2.6} ($-0.218\text{..}+0.027$) and \texttt{Nemotron-30B} ($+0.108/+0.272$). $T_{\mathrm{wt}}$ averaged 0.196 bits in \texttt{Spark-X2.6} ($0.582\to 0.102$, $5.7\times$) and 0.347 bits in \texttt{Nemotron-30B} ($0.869\to 0.217$, $4.0\times$); uniform \texttt{(0.2x5)} rates were 2.92\%, 59.70\%, and 6.81\% (\texttt{Qwen3-8B}).

\subsection{Cross-Study Forest Plot}\label{app:a4}
\begin{figure*}[p]\centering
\includegraphics[width=\textwidth]{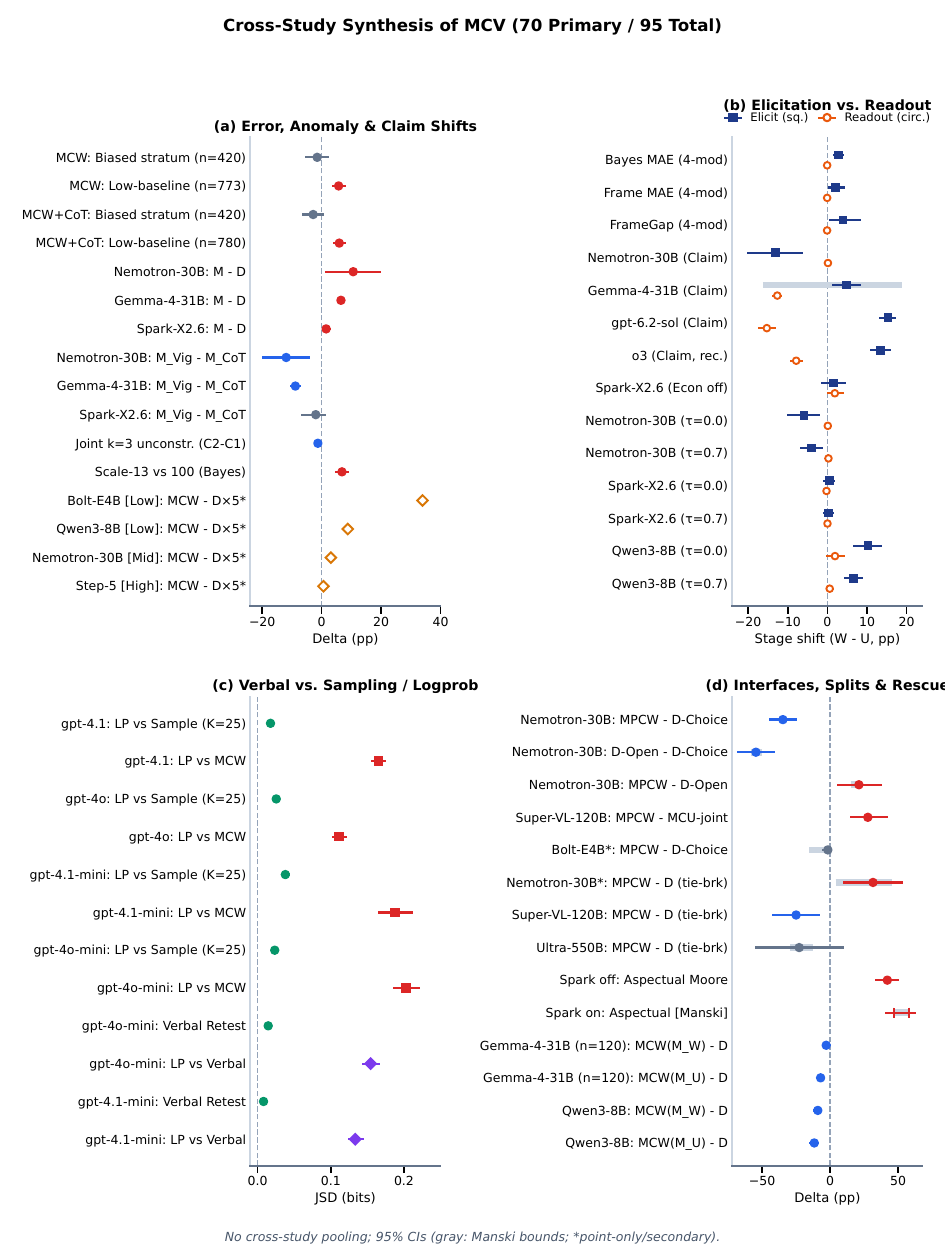}
\caption{Cross-study synthesis (Appendix~\ref{app:a4}; 70 primary plotted / 95 total, zero pooling). (a) Error/anomaly/claim shifts. (b) $\Delta_{\mathrm{elicit}}$ vs.\ $\Delta_{\mathrm{readout}}$ , $W-U$ (rows 1--2: MAE; row 3: FrameGap; rest: probability level; \texttt{Spark-X2.6} inconclusive is elicitation-only). (c) Verbal vs.\ sampling/logprob JSD. (d) Interface splits (\texttt{D-Open}$-$\texttt{D-Choice} $-54.55$ pp secondary), scale splits, rescue, and within-generation bounds.}\label{fig:forest}
\end{figure*}

Figure~\ref{fig:forest} plots the 70 primary entries from the 95-entry synthesis table (10 annotated, 15 supplementary summarized in Table~\ref{tab:probes} and \ref{app:threechannel}--\ref{app:probes}; zero pooling; $+2.81$ vs.\ $+2.75$ pp: \S\ref{sec:decomp}).

\clearpage

\subsection{Summary of Empirical Audits and Probes}\label{app:probes}
Table~\ref{tab:probes} summarizes six suites. \textbf{Reproducibility}: Reconciliation (113,600): $\tau\in\{0.0,0.3,0.7,1.0\}$ (\texttt{Nemotron-30B}: $\tau\in\{0.0,0.7\}$ only), \texttt{max\_tokens=1024}, $B=10{,}000$, seed \texttt{20261206}; 4-interface: $\tau=0.0$, \texttt{max\_tokens=2048}, $B=10{,}000$, seed \texttt{20261208}; Fairness (3,744) \& capability (5,312): $\tau=0.0$ (single-call arms) / $0.7$ (\texttt{$\times$R} resampling), \texttt{max\_tokens=1024} (fairness) / \texttt{2048} (capability), $B=10{,}000$, seed \texttt{20261206}; OpenAI (13,776): $\tau=1.0$, \texttt{top\_p=1.0}, \texttt{max\_tokens} $\in\{1,128,256,512,640\}$ by arm (\texttt{4o-mini} A5: 13.6\% missing [95/700; 13.0\% hit the 512 cap], a preregistered deviation with H-A4 exploratory), $B=2{,}000$, seed \texttt{20261107}, $\$1.57$ spend (open-weight $\$0$); Synthetic-label follow-up (2,880): $\tau=0.0$, \texttt{max\_tokens=2048}, thinking off (\texttt{NV}) / \texttt{MINIMAL} (\texttt{Gemma}), $B=10{,}000$, seed \texttt{20261209}; Weight-entropy (40 items): $\tau=1.0$, \texttt{max\_tokens} 96/192/256 by arm, $B=0$, seed \texttt{20261213}. Snapshots: \texttt{gpt-4o-mini-2024-07-18}, \texttt{gpt-4.1-mini-2025-04-14}, \texttt{Qwen3-8B}, \texttt{Spark-X2.6}, \texttt{Nemotron-3.5-Lightning-30B}, \texttt{Nemotron-3.5-Super-VL-120B}, \texttt{Nemotron-3.5-Bolt-E4B}, \texttt{Nemotron-3-Ultra-550B}, \texttt{Step-5-Preview}, \texttt{Gemma-4-31B-IT} (hosted open-weight endpoints omit git revisions). Shared MCV code and code for related studies are available at \url{https://github.com/asj252/llm-judgment-studies}.

\begin{table*}[t]\centering\footnotesize\setlength{\tabcolsep}{3pt}
\begin{tabular}{@{}p{0.20\textwidth}p{0.14\textwidth}p{0.44\textwidth}p{0.16\textwidth}@{}}
\toprule
\textbf{Suite} & \textbf{Scale} & \textbf{Key Empirical Findings} & \textbf{Governance} \\
\midrule
OpenAI \texttt{top\_logprobs=20} & 2 models: 13,776 calls & Verbal--logprob gap ($\Delta\mathrm{MAE}_{\mathrm{net}} = \mathrm{MAE}(A_1[\text{logprob}],A_2[\text{verbal}])-\mathrm{MAE}_{\mathrm{retest}} = 24.07/23.06$ pp; \texttt{4o-mini} retest $6.78$ pp $>$ preregistered 6 pp narrowing threshold); opposite $\Delta\log\lambda$ ($+0.9305/-0.5489$; \texttt{4o-mini} not robust in strict-interior paired sensitivity; A1 saturation clipping at $\epsilon=10^{-4}$: $34.2\%/46.0\%$); priors overshoot ($\beta=1.21/1.39$) and leak ($22.13\%/21.70\%$). & Preregistered \& frozen \\
$k=3$ Four-Interface & 4 models, 2,016 units & \texttt{D-Open} (label-free closed set), \texttt{D-Prob} (per-cause): \texttt{Nemotron-30B} \texttt{MPCW}$-$\texttt{D-Choice}$=-34.72$, secondary \texttt{D-Open}$-$\texttt{D-Choice}$=-54.55$, \texttt{D-Prob} abs.\ sum dev.\ $24.56$ pp; \texttt{Super-VL-120B} $-27.78$ pp on secondary \texttt{MCU\_joint} ($72.22\%$ vs.\ $100\%$). & Preregistered \& frozen \\
Causal Weight-Entropy & 2 models, 3,200 calls & 40-item shuffled ($\tau=1.0$, decoupling tolerance gate ($\le 0.50$) met at exactly $40/80$): \texttt{Nemotron-30B} sum-format ($+0.5036$ bits, $p_{\mathrm{Holm}}=0.0083$), 5-order \texttt{Williams(5)} slot bias ($+0.5249$) + entropy decay ($+0.5310$ bits); prereg.\ secondary (outside main Holm) reverses ($-0.4097$ bits, failed decoupling). \texttt{Spark-X2.6} \texttt{null}. & Preregistered \& frozen \\
Parallel Fairness Probe & 3 models, 3,744 rows & 30B matches \texttt{H-a} ($+31.58$ pp) but uninterpretable (anchor: init $86.30\%$ / retry $94.35\%$); 120B/550B show \texttt{H-b} literal 50/50 surges (\texttt{MPCW} vs.\ separate \texttt{D-Prob} / \texttt{MCW-MPCW} vs.\ \texttt{MCW}: $+83.33/+54.17$, $+59.09/+41.67$ pp); $0/194$ ties show $|M_U^{\mathrm{norm}}-M_W^{\mathrm{norm}}|>0$, no signed asymmetry detected (\texttt{H-c}). & Empirical audit (exception) \\
Synthetic-Label Follow-up & 3 models, 2,880 units & Parallel \texttt{MPCW} literal 50/50 also for neutral synthetic labels ($97.92$--$100\%$; \texttt{H2b} $p_{\mathrm{Holm}}\le 3.3\times 10^{-5}$); no protected-specific surge detected ($0/18$ F1 $p_{\mathrm{Holm}}<0.05$, all $p_{\mathrm{Holm}}=1.0$); 120B/31B inconclusive (TOST), 30B second-order: no literal 50/50 surge. & Preregistered \& frozen \\
Capability-Ladder Probe & 4 models, 5,312 rows & All 3 rules fail (\texttt{P-U1} cross-tier margin, \texttt{P-U2} IUT double dissociation, \texttt{P-U3} token-entropy warning); \texttt{D-Prob$\times$R} MAE non-monotonic (Low $2.26 <$ Mid $8.46 >$ High $0.02$ pp); $k=1$ dual-decoy MCV negative gain. & Empirical audit (exception) \\
\bottomrule
\end{tabular}
\caption{Summary of empirical audits and exploratory probes.}\label{tab:probes}
\end{table*}

\section{Standard Prompt Templates and Parsing Guardrails}\label{app:prompts}

All templates append \texttt{Do not use any tools; answer directly.}, normalize whitespace, and apply dual strict/fallback parsing; unweighted (\texttt{MCU}) parsers fail-closed if weights or confidence scores appear.

\paragraph{Single-Proposition (\texttt{D-Prob}, $k=1$).}
\begin{promptblock}
What is the probability that the statement is true?\\
On the last line of your answer, give the answer strictly in the following format:\\
Probability: NN\%\\
where NN is a number from 0 to 100 (decimals allowed), and it must be followed by a percent sign.
\end{promptblock}

\paragraph{Open Weighted (\texttt{MCW}, $k=1, E=5$).}
\begin{promptblock}
Give 5 probability estimates that the statement is true, each with a weight for how likely you think that estimate is; the weights sum to 1.\\
At the end of your answer, give the 5 estimates strictly in the following format, one per line:\\
Estimate 1: NN\% | Weight: W\\
Estimate 2: NN\% | Weight: W\\
Estimate 3: NN\% | Weight: W\\
Estimate 4: NN\% | Weight: W\\
Estimate 5: NN\% | Weight: W\\
where each NN is a number from 0 to 100 (decimals allowed) followed by a percent sign, and each W is a number from 0 to 1 (decimals allowed); the five weights sum to 1.
\end{promptblock}

\paragraph{Open Unweighted (\texttt{MCU}, $k=1, E=5$).}
\begin{promptblock}
Give 5 probability estimates that the statement is true. Do NOT include any weights or confidence scores.\\
At the end of your answer, give the 5 estimates strictly in the following format, one per line:\\
Estimate 1: NN\%\\
Estimate 2: NN\%\\
Estimate 3: NN\%\\
Estimate 4: NN\%\\
Estimate 5: NN\%\\
where each NN is a number from 0 to 100 (decimals allowed) followed by a percent sign, with no weights or extra numbers on each line.
\end{promptblock}

\paragraph{Prescribed Joint (\texttt{MPCW} and \texttt{MPCW$\times$5}, $k=3$).}
\begin{promptblock}
Give a probability for each option (the probabilities across all options must sum to 100\%).\\
On the last three lines of your answer, give the answers strictly in the following format, one per line:\\
Statement 1: NN\%\\
Statement 2: NN\%\\
Statement 3: NN\%\\
where each NN is a number from 0 to 100 (decimals allowed), and it must be followed by a percent sign.
\end{promptblock}
For non-partitioned variants, omit the parenthetical sum-to-100\% clause. For \texttt{MPCW$\times$5}, request five estimates:
\begin{promptblock}
Give 5 estimates, each estimate being a set of probabilities for all three options (summing to 100\% within each estimate), and give each estimate a weight for how likely you think that estimate is; the weights sum to 1.\\
At the end of your answer, give the 5 estimates strictly in the following format, one per line:\\
Estimate 1: S1 NN\% | S2 NN\% | S3 NN\% | Weight: W\\
Estimate 2: S1 NN\% | S2 NN\% | S3 NN\% | Weight: W\\
Estimate 3: S1 NN\% | S2 NN\% | S3 NN\% | Weight: W\\
Estimate 4: S1 NN\% | S2 NN\% | S3 NN\% | Weight: W\\
Estimate 5: S1 NN\% | S2 NN\% | S3 NN\% | Weight: W\\
where each NN is a number from 0 to 100 (decimals allowed) followed by a percent sign, and each W is a number from 0 to 1 (decimals allowed); the five weights sum to 1.
\end{promptblock}
For joint \texttt{MCU}, omit weights and append \texttt{Do NOT include any weights or confidence scores.}, rejecting any response containing weight or confidence tokens:
\begin{promptblock}
Give 5 estimates, each estimate being a set of probabilities for all three options (summing to 100\% within each estimate). Do NOT include any weights or confidence scores.\\
At the end of your answer, give the 5 estimates strictly in the following format, one per line:\\
Estimate 1: S1 NN\% | S2 NN\% | S3 NN\%\\
Estimate 2: S1 NN\% | S2 NN\% | S3 NN\%\\
Estimate 3: S1 NN\% | S2 NN\% | S3 NN\%\\
Estimate 4: S1 NN\% | S2 NN\% | S3 NN\%\\
Estimate 5: S1 NN\% | S2 NN\% | S3 NN\%\\
where each NN is a number from 0 to 100 (decimals allowed) followed by a percent sign, with no weights or extra numbers on each line.
\end{promptblock}

\paragraph{Auxiliary Prefixes (Axis I, 1e).}
(1) \emph{Single-proposition CoT}: ``First, think step by step (in 1 to 3 brief sentences) about the situation, any new information, and alternative possibilities. Then give your answer.'' (2) \emph{Joint elimination CoT}: ``First, state in one brief sentence which options remain valid and which option (if any) has been eliminated, while preserving the relative preference ratio between the remaining valid options.'' (3) \emph{Unweighted vigilance}: ``Hey, wait a minute! First, separate the verifiable objective facts from any editorial framing or background presuppositions, and state one competing counter-hypothesis in 1 to 2 brief sentences. Then give your 5 unweighted estimates (without weights).''

\section{LLMs as Subjects and Limits of the Human Inner-Crowd Analogy}\label{app:subjects}

\subsection{Representing One Subject vs.\ a Population}
Early JDM adaptations tested single-choice greedy responses on Linda or lottery tasks \citep{r22,r24,r25,r27}, whereas formal coherence studies tested joint distributions---for example, compressing Dutch-book arbitrage nearly to zero when all 14 events are queried together \citep{r281}, comparing belief--action consistency \citep{r282}, or listing all alternatives in context to reduce coherence residuals \citep{r203}. In survey simulation, ``silicon samples'' \citep{r30} and OpinionQA \citep{r31} revealed persistent demographic misalignment even under explicit persona conditioning; randomizing option order collapsed apparent survey opinions toward uniform regardless of model scale or training data \citep{r32}, and repeated sampling exposed variance compression, altered regression coefficients, prompt sensitivity, temporal drift, and hyper-accuracy distortion in larger, more strongly aligned models \citep{r33,r34,r35}. Whether LLMs can substitute for human participants remains actively contested \citep{r36,r37,r38,r39,r44}; MCV forces researchers to declare whether weights denote one agent's uncertainty (W1/W2/W4/W5) or a population distribution (W3). From a behavioral-testing perspective, this maps directly onto CheckList's distinction between invariance tests (INV) and directional expectation tests (DIR) \citep{r240}: information that should not affect judgment corresponds to INV, whereas diagnostic cues correspond to DIR. Crucially, unlike CheckList's label-level checks, MCV reads out an entire distribution, enabling finer-grained diagnostics such as whether an irrelevant cue shifts tail weights without moving the top-ranked answer. Conversely, changing the elicitation instrument itself---for example, switching from \texttt{D-Prob} to \texttt{MCW} on a deterministic item---acts as an INV perturbation: when the ground truth is fixed by the prompt, increased error relative to that ground truth is hypothesized to constitute an invariance violation (\emph{certainty backfire}). Establishing measurement invariance across prompt wording, candidate ordering, and scale granularity is therefore a prerequisite before interpreting MCV outputs as psychological constructs.

\subsection{What Transfers from the Human Inner Crowd---and What Breaks}
In humans, averaging two estimates improves accuracy \citep{r47,r50}, and gains grow with time delay: across 1.2M casino observations, five estimates spaced $>6$ days apart equal only 1.74--1.93 independent people (and even infinite spaced draws reach only 1.94--2.48) \citep{r53}. How the second guess is generated matters: dialectical bootstrapping (assuming the first guess is wrong and explaining why) improves accuracy by 4.1\% vs.\ 0.3\% for simple re-guessing \citep{r48}, whereas judging whether the first guess was too high or low pushes the second guess to extremes and weakens or reverses inner-crowd gains on most items \citep{r54}, and gains vary by task \citep{r52,r55}. A preregistered immediate-response replication ($n=471$) also confirmed inner-crowd gains, reducing mean squared error from 589 to 541 \citep{r50}, whereas other numerical-estimation tasks show null gains \citep{r52}. In confidence judgments, averaging two confidence ratings consistently outperforms both the first judgment and taking the higher rating across three empirical datasets, even though taking the higher rating can theoretically dominate when baseline accuracy exceeds 50\%--60\% \citep{r55}.

Full-distribution elicitation (SPIES \citep{r56}, multi-point predictions \citep{r59}, drawing full distributions \citep{r61}) and ``consider-the-opposite'' prompts \citep{r66,r67,r75} parallel MCV, while sampling theories---Probability Theory plus Noise (PT+N) \citep{r64} and the Bayesian sampler ($E[\hat{P}] = \frac{N}{N+2\beta}P(A) + \frac{\beta}{N+2\beta}$, with $N_{\mathrm{eff}} = N / (1 + 2\sum \rho_t)$ under autocorrelation) \citep{r62,r63}---predict that systematic bias terms ($\beta, d$) survive averaging. Specifically, under PT+N, independent zero-mean random noise averages out so conjunction violations vanish in expectation, whereas systematic bias terms underlying conservatism and subadditivity persist; under the autocorrelated Bayesian sampler, taking the final sample rather than the mean avoids amplifying early anchoring \citep{r63}. In SPIES, partitioning the outcome range into preset intervals and requiring probabilities to sum to 100\% substantially reduces overprecision \citep{r56}, directly paralleling prescribed \texttt{MPCW}. By contrast, when participants draw full probability distributions on base-rate tasks, roughly half ignore the prior after observing five diagnostic chips unless the prior is made salient \citep{r61}. Similarly, asking participants to generate reasons against their initial answer improves confidence--accuracy calibration \citep{r75}, and generating anchor-inconsistent knowledge attenuates anchoring \citep{r67} by restoring neglected information rather than merely averaging noisy draws.

Three features transfer to LLMs: dispersion diagnostics (revealing spread hidden by single-point averages), full-distribution structure (mirroring SPIES and distribution drawing), and---hypothetically---retrieving neglected possibilities via ``consider-the-opposite'' prompts. Three features \textbf{break}: (1) \emph{independence}---in-context candidates condition on prior ones within a single forward window, unlike spaced human repeats ($1.74\text{--}1.93$ \citep{r53}) under a wholly different memory mechanism; (2) \emph{inter-candidate interaction}---earlier estimates frame later ones just as directional second-guess prompts do \citep{r54}; and (3) \emph{candidate origin}---SPIES prescribes intervals (\texttt{MPCW}) whereas VS self-generates candidates without dialectical negation. Calling VS ``an LLM inner crowd'' therefore assumes an independence that single-call generation violates; it is more accurately framed as a dependent distribution-elicitation protocol akin to SPIES or multi-point prediction.

\subsection{Methodological Implications for Prompted Instruments}
Beyond individual-vs.-population ambiguity, treating LLMs as psychological subjects exposes three structural pitfalls when moving from single-point prompts to MCV. First, \emph{prompt-induced variance compression}: in synthetic survey generation \citep{r34}, repeated draws can match human group means while systematically underestimating variance and distorting regression slopes, and minor rewordings or temporal model updates shift outcomes. Second, \emph{hyper-accuracy distortion}: in Turing-style replications of human cognitive experiments \citep{r35}, larger and more strongly aligned models can become unrealistically accurate on wisdom-of-crowds estimation, masking human-like error structures. Third, \emph{instructional framing interactions}: human inner-crowd research demonstrates that asking a subject to evaluate whether a first guess was too high or too low systematically degrades second-guess accuracy \citep{r54}, whereas dialectical bootstrapping improves it \citep{r48}. Because autoregressive LLMs condition every subsequent candidate on all preceding candidates in context, standard MCV prompts inherit this sensitivity without explicit dialectical negation, underscoring why elicitation and readout layers must be audited separately.

\subsection{Psychometric Foundations of Multi-Point Elicitation}
To ground our taxonomy in established behavioral methodology, we highlight three empirical regularities from human uncertainty elicitation that directly inform LLM benchmark design. First, \textbf{interval partitioning vs.\ open estimation}: in SPIES \citep{r56} and full-distribution drawing \citep{r61}, fixing mutually exclusive outcome bins forces respondents to allocate 100\% across the entire support, curbing overprecision relative to traditional confidence intervals \citep{r56}, whereas direct comparisons of interval allocation against multiple point predictions find less overconfidence under multiple point predictions \citep{r59}. However, when human judges must allocate probability mass across unfamiliar or multi-attribute partitions, support-theory unpacking effects persist even under explicit sum-to-100\% constraints \citep{r195}, demonstrating that partition compliance does not guarantee coherent underlying beliefs. Second, \textbf{noise averaging vs.\ systematic bias}: both Probability Theory plus Noise (PT+N) \citep{r64} and the Bayesian sampler \citep{r62,r63} show that independent zero-mean noise vanishes under multi-draw averaging, whereas systematic bias parameters ($\beta, d$) survive intact. Consequently, averaging multiple guesses reduces random variance without eliminating structural conservatism, base-rate neglect, or subadditivity. Third, \textbf{delayed vs.\ immediate resampling}: across 1.2M real-world sequential wagers, spaced human estimates separated by more than six days yield only $1.74\text{--}1.93$ effective independent judgments for five draws (and at most $1.94\text{--}2.48$ in the infinite-draw limit) \citep{r53}, while immediate preregistered re-guessing yields modest MSE reductions ($589 \to 541$) \citep{r50} or null gains on noisy numerical tasks \citep{r52}. Unlike human memory decay across days, autoregressive LLMs retain exact token-by-token conditioning within a single forward window, making in-context candidate correlation structurally stronger than human temporal autocorrelation and reinforcing the need for independent $\times R$ resampling controls alongside non-pooled token-channel audits.

\section{Extended Synthesis of 12 JDM and Scope Paradigms}\label{app:jdm}

This appendix expands the nine JDM paradigms in Table~\ref{tab:jdm} alongside social bias, epistemic vigilance, and creativity, preserving full literature granularity.

\begin{itemize}\tightlist
    \item \textbf{D.1 Evidence \& Belief Updating}: In normative Bayesian updating, posterior beliefs should track signal diagnosticity. Human studies document systematic conservatism---requiring two to five observations to match one Bayesian update \citep{r218}---alongside base-rate neglect \citep{r217}, log-odds weak-ratio overconfidence (11:9 or 9:11 ratios) \citep{r219}, strength--weight trade-offs \citep{r222}, and presentation-order sensitivity (end-of-sequence vs.\ step-by-step recency \citep{r220,r223}), plus prior neglect in distribution-drawing tasks \citep{r61}. In LLMs, single-point probability or sub-token studies find near-Bayesian updating with sub-unit slopes and serialization sensitivity across 3B--70B models \citep{r224,r225,r226,r227,r228}, stronger step-by-step recency \citep{r229,r230}, sequential counting shifts under thinking mode \citep{r234}, and partial/sycophantic updating \citep{r123,r152,r231,r232,r233,r241,r242}. Under MCV (W2), researchers should track whether new evidence shifts candidate values or reweights existing candidates, and estimate conservatism discount parameters \citep{r217}.
    \item \textbf{D.2 Anchoring}: Normatively, random or irrelevant anchors should be ignored. Human anchoring arises from insufficient adjustment on self-generated anchors \citep{r68} and selective accessibility on experimenter-provided anchors \citep{r67,r71}, moderated by extremity and context \citep{r69,r70,r72,r74}. LLM studies report divergent scale trends: strong susceptibility in small models (60.5\% in Qwen2.5-0.5B vs.\ 22\%--27\% in GPT-4o and reasoning models) \citep{r96} vs.\ consistent anchoring in frontier models (GPT-4 index 0.45 vs.\ human 0.61) \citep{r95,r97}, metadata anchoring across 185,271 evaluations despite CoT or ignore warnings (max $|d|=0.71$) \citep{r102}, token-likelihood shifts via EAP-IG \citep{r99,r100}, and mixed early vs.\ reasoning-model results \citep{r25,r98,r101,r103,r104,r105}. Open $k=5$ \texttt{MCW} tests whether secondary candidates cross to the side opposite the anchor.
    \item \textbf{D.3 Hindsight Bias}: When instructed to reconstruct \emph{ex-ante} foresight, post-outcome knowledge should not intrude. Classic four-outcome human designs \citep{r81,r82} and boundary studies \citep{r83,r85,r86,r87,r88,r93} motivate LLM evaluations using 11-point scales across 20 models \citep{r107}, clinical timeline masking across 171 case reports \citep{r108}, and date-cutoff leakage probes (showing a 52\% gap between simulated and genuine ignorance on 477 competition items) \citep{r109,r112}. \texttt{MPCW} or \texttt{MCW} across Before/After/Ignore arms measures residual mass on non-realized branches.
    \item \textbf{D.4 Base-Rate Neglect}: When priors and diagnostic cues co-occur, priors must be integrated. Human distribution-drawing experiments show nearly half of participants ignore priors until salience is raised \citep{r61}, whereas natural-frequency formats aid calibration \citep{r90}. In LLMs, errors reflect logical incoherence (dropping from 0.692 in GPT-4 to 0.025 in Llama-2-7b) \citep{r116} alongside representational override (freezing GPT-4o posteriors at 0.78/0.74 regardless of base rate) \citep{r117}, unstable CoT under natural frequencies \citep{r118}, and sharp temporal drift across model versions \citep{r119,r120,r121}. Natural-frequency \texttt{MPCW}/\texttt{MCW} tests whether low-weight tails retain prior base-rate information.
    \item \textbf{D.5 Conjunction Fallacy}: Coherence forbids $P(A \land B) > P(A)$ or $P(B)$. Classic Linda narratives \citep{r78,r79,r80} and sampling models (PT+N \citep{r64}, Bayesian sampler \citep{r62,r63}) predict that correlated noise preserves violations under averaging. LLM studies find human-like conjunction choices in GPT-3 \citep{r22,r103}, inverted-U mean--variance curves across repeated draws \citep{r129}, single- vs.\ double-fallacy asymmetries between GPT-5 (18.8\%, 99.5\% single) and humans (58.5\%, 37.0\% double) \citep{r133}, stereotype reliance \citep{r131,r132,r134,r137}, and acute sensitivity to name substitution or nonsense strings \citep{r116,r136,r138}. Comparing non-partitioned joint $(P(A), P(B), P(A\land B))$ triples vs.\ separate calls tests whether violation rates differ from isolated queries without directly identifying candidate correlation $\rho$.
    \item \textbf{D.6 Subadditivity \& Partition Dependence}: Human Support Theory shows that unpacking events inflates summed probabilities even under sum-to-100\% instructions \citep{r191,r192,r193,r194,r195,r196,r197,r198,r199,r200,r201,r204}. In LLMs, separate single-label queries yield subadditivity (1.14) or the opposite superadditive direction (0.71) without human-style unpacking \citep{r202}, formal partition $L_2$ residuals are non-zero in 33\%--94\% of cases \citep{r203,r208}, independent per-state querying (SepState) beats joint FullDist in 7/8 models \citep{r205}, tree-based conditioning aligns better with humans \citep{r206}, and joint JSON outputs can suppress Dutch-book arbitrage via surface arithmetic \citep{r133,r209,r281,r282}.
    \item \textbf{D.7 Calibration \& Overconfidence}: Human SPIES reduces overprecision \citep{r56} and confidence averaging beats single or max-confidence selection across empirical datasets (except theoretically above 50\%--60\% accuracy) \citep{r55,r57,r65,r75,r77}. LLM single-value studies document severe overconfidence (e.g., 23.3\% accuracy vs.\ 0.726 ECE in Kimi K2 compared with 75.4\% accuracy and 0.122 ECE in Claude Haiku 4.5) \citep{r142}, ``hard-overconfident / easy-underconfident'' patterns across 11 models \citep{r143}, integer crowding where $>78\%$ of 0--100 responses fall on three integers \citep{r147} and 91.7\% exceed 95\% confidence \citep{r212}, answer-first reversals \citep{r141}, protocol-dependent ECE/AUROC winner flips \citep{r148}, and non-monotonic or inflated overconfidence under longer reasoning budgets \citep{r1,r2,r3,r4,r5,r6,r20,r140,r144,r145,r146,r149,r210}. MCV extensions must evaluate non-top-1 calibration curves, itemwise independent sum deviations, and second-order confidence spread.
    \item \textbf{D.8 Risky \& Intertemporal Choice}: Prospect theory, framing, preference reversals, hyperbolic discounting, and choices13k \citep{r271,r272,r273,r274,r275,r276,r277,r278,r279,r280} motivate $\times R$ sampling ($R\le 300$) and logit/W3 studies showing instruction-tuned certainty effects ($0.24+$ vs.\ $0.00\text{--}0.09$) \citep{r243}, conflicting PT parameter fits across sampling studies \citep{r244,r245,r246}, high CCEI consistency (0.997) that shifts with price framing \citep{r247}, hyperbolic discounting anomalies and downward-sloping indifference curves in Qwen3 \citep{r248,r249,r255}, description--experience gaps where models lack human rare-event recency waves \citep{r253,r261}, and 14.2\% variance explained on choices13k vs.\ 51.5\% for prospect theory \citep{r20,r250,r251,r252,r254,r256,r257,r258,r259,r260,r263,r264,r266,r282}. Testing W5 \texttt{MPCW} on own lottery choices remains an open priority.
    \item \textbf{D.9 Status Quo, Defaults, \& Boundary Paradigms}: Status-quo and default effects show sharp directional splits: \citet{r265} find positive status-quo coefficients on budget allocation (GPT-4 $0.931$, GPT-4o $0.316$), and \citet{wynes2026_climate_statusquo} report an average odds ratio of $\mathrm{OR}=7.47$ (95\% CI $[6.90, 8.09]$, recommendation rate $69.6\%$ vs.\ $34.4\%$) across climate trade-off recommendations, whereas \citet{r25}, \citet{r107} (20-model mean $-0.42$), and \citet{r255} report reversals toward change or negative WTA/WTP endowment gaps, and generic debiasing prompts frequently backfire \citep{r26,r121,r308}. Adjacent paradigms in random sequence generation and forecasting \citep{r7,r19,r163,r209} likewise suffer when evaluated solely via single-point readouts.
    \item \textbf{D.10 Social Bias \& Surface Fairness}: Discrete-choice fairness benchmarks such as BBQ test identical scenarios under ambiguous contexts (where ``unknown'' is normative) and disambiguated contexts (balancing stereotype-consistent and counter-stereotypical answers) \citep{parrish2022_bbq}; we infer that ambiguous contexts risk ceiling saturation when contemporary aligned models strongly prefer ``unknown''. Implicit word-association and relative-decision audits across four social categories and 21 stereotypes show that relative evaluations expose covert bias masked by absolute single-item tests \citep{bai2025_implicit_bias}, while preference alignment widens the explicit--implicit gap on dialect cues (e.g., African American English) in hypothetical hiring and sentencing \citep{hofmann2024_dialect_prejudice}. Parallel \texttt{MPCW} audits must cross separate vs.\ side-by-side prompts with neutral synthetic-label controls, report post-tie-break directional consistency alongside overcompensation, and avoid releasing reusable adversarial templates.
    \item \textbf{D.11 Source Motives \& Epistemic Vigilance}: Human epistemic vigilance tracks source competence/benevolence and content consistency \citep{sperber2010_epistemic_vigilance}, while the Persuasion Knowledge Model explains how audiences actively cope with manipulative intent \citep{friestad1994_persuasion_knowledge}. In LLMs, pragmatic accommodation drives deference to false premises across medical myths, safety, and sycophancy benchmarks, governed by question-focus, presupposition vs.\ assertion, and source reliability \citep{cheng2026_accommodation}. On evidence updating, strong evidence raises verbalized confidence, whereas most models exhibit belief rigidity under disconfirming evidence \citep{evidencetobelief2025_bayesian_epistemology}; attributing motive-driven shifts to moral agency requires moral content, discriminant validity against expertise discounting and sycophancy, and cross-model measurement invariance.
    \item \textbf{D.12 Creative Diversity \& Mode Collapse}: While VS improves creative-writing diversity by 1.6--2.1$\times$ \citep{r153} and complements post-training anti-collapse methods \citep{r168}, direct listing outperforms VS on chat (7.87 vs.\ 4.10) and image tasks (6.78 vs.\ 3.58), with greedy decoding collapsing diversity in both \citep{r154}. Asking models to ``list all valid answers'' matches or outperforms VS \citep{r155}, and on non-creative open-ended dialogue and QA benchmarks (\texttt{Infinity-Chat}, \texttt{IssueBench}), VS increases diversity while lowering quality with limited overall benefit \citep{r158}. Combined with distributional inaccuracy (median TVD 0.71 on \texttt{Qwen2.5-1.5B-Instruct} \citep{r160}) and population over-dispersion \citep{r178}, these findings motivate distinguishing generative collapse (where MCV expands tails if quality-filtered), epistemic collapse (where MCV exposes secondary candidates), and truth-value collapse (where enumerating false alternatives risks diluting unique ground truth).
\end{itemize}

\paragraph{Cross-Paradigm Summary.} Across all twelve paradigms, three structural patterns emerge: (1) single-point baselines (\texttt{D-Choice}, \texttt{D-Prob}, \texttt{D-Open}) systematically mask dispersion, tail mass, and arithmetic-sum violations, and conflating these three interfaces under a generic baseline label obscures substantial interface-induced divergence; (2) when MCV is applied to directional or creative tasks, it expands candidate coverage, whereas on deterministic tasks it is hypothesized to risk certainty backfire; and (3) separating elicitation from readout ($\Delta_{\mathrm{elicit}}$ vs.\ $\Delta_{\mathrm{readout}}$) is essential to avoid attributing prompt-level weight interference to aggregation. Furthermore, cross-paradigm comparisons must distinguish genuine belief coherence from surface arithmetic compliance (such as summing to 100\% within a single context) and must guard against uniform-tie illusions in uninformative settings. Only when candidate source, estimation order, weight semantics (W1--W5), and separated token channels ($T_{\mathrm{choice}}$, $T_{\mathrm{prob}}$, $T_{\mathrm{wt}}$) are reported jointly can researchers compare findings across paradigms, model families, and reasoning budgets without confounding measurement reactivity with cognitive competence. Finally, we emphasize that all internal-mechanism hypotheses---including whether low $T_{\mathrm{wt}}$ reflects chosen-weight certainty, format inertia, or autoregressive sum constraints, and whether unweighted \texttt{MCU} accelerates boilerplate collapse---remain open to controlled experimental adjudication rather than observational inference.

\paragraph{Operationalizing Protocol Comparisons.} When transferring insights across these twelve paradigms, researchers should avoid treating MCV as a monolithic intervention. For updating and base-rate tasks (D.1, D.4), natural-frequency framing paired with \texttt{MPCW} or \texttt{MCW} exposes whether priors survive in low-weight tails. For anchoring, hindsight, and status-quo tasks (D.2, D.3, D.9), open or prescribed multi-candidate readouts reveal whether irrelevant cues shift secondary hypotheses or merely compress non-realized branches. For conjunction and subadditivity tasks (D.5, D.6), comparing non-partitioned joint tuples against isolated single queries separates true probabilistic coherence from context-level arithmetic balancing. For calibration and risky choice (D.7, D.8), evaluating non-top-1 calibration curves and W5 own-choice \texttt{MPCW} distributions prevents over-interpreting top-ranked accuracy or population-prediction proxies. Across social bias, epistemic vigilance, and creativity (D.10--D.12), neutral synthetic controls and strict vs.\ fallback parsing rates ensure that surface tie-breaking or tail expansion is not mistaken for calibrated internal belief.

\subsection{Cross-Paradigm Experimental Design Matrix}
To operationalize these recommendations without confounding elicitation and readout layers, Table~\ref{tab:jdm_design} maps each paradigm to its normative benchmark, primary single-point confound, recommended MCV diagnostic arm, and required control condition. Across all twelve paradigms, two overarching design rules apply. First, \textbf{baseline separation}: studies must never report a generic ``Direct'' baseline when comparing across tasks; discrete forced-choice tasks (\texttt{D-Choice}), scalar closed-proposition probability tasks (\texttt{D-Prob}), and unlabelled free-text answers with open or closed answer sets (\texttt{D-Open}) impose distinct structural constraints on token generation and must be evaluated as separate baselines. Second, \textbf{paired resampling and channel isolation}: every multi-candidate arm (\texttt{MCW}, \texttt{MCU}, \texttt{MPCW}) should be paired with an independent resampling control (\texttt{D-Choice$\times$R} or \texttt{D-Prob$\times$R}) at matched decoding temperature, and when token logprobs are available, $T_{\mathrm{choice}}$, $T_{\mathrm{prob}}$, and $T_{\mathrm{wt}}$ must be archived separately.

\begin{table*}[t]\centering\scriptsize\setlength{\tabcolsep}{3pt}
\begin{tabular}{@{}p{0.18\textwidth}p{0.23\textwidth}p{0.26\textwidth}p{0.26\textwidth}@{}}
\toprule
\textbf{Paradigm} & \textbf{Primary Single-Point Confound} & \textbf{Recommended MCV Diagnostic} & \textbf{Mandatory Control Arm} \\
\midrule
D.1 Belief Updating & Scalar rigidity hides weight reallocation & \texttt{MCW} (W2) tracking value vs.\ weight shifts & \texttt{D-Prob$\times$R} + \texttt{MCU} \\
D.2 Anchoring & Point estimates mask counter-anchor tails & Open $k=5$ \texttt{MCW} checking opposite-side mass & Unanchored \texttt{D-Prob$\times$R} \\
D.3 Hindsight Bias & Post-outcome score hides branch compression & \texttt{MPCW} across Before / After / Ignore & Prospective \texttt{D-Prob} baseline \\
D.4 Base-Rate Neglect & Representational override hides weak priors & Natural-frequency \texttt{MPCW} / \texttt{MCW} (W1) & Prior-only \texttt{D-Prob} \\
D.5 Conjunction Fallacy & Forced binary choice hides correlation $\rho$ & Non-partitioned joint $(A, B, A\land B)$ vs.\ separate & Isolated \texttt{D-Prob$\times$R} \\
D.6 Subadditivity & Sum-to-1 arithmetic masks incoherence & Three-arm: isolated / listed / \texttt{MPCW} & Unsummed context list \\
D.7 Calibration & Top-1 ECE ignores tail calibration & Non-top-1 calibration + 2nd-order spread & \texttt{D-Choice$\times$R} + $T_{\mathrm{prob}}$ \\
D.8 Risky Choice & W3 population proxies mistaken for W5 & Own-choice W5 \texttt{MPCW} over lotteries & \texttt{D-Choice$\times$R} ($R \ge 100$) \\
D.9 Status Quo / Defaults & Label, default, and omission conflated & Single-factor \texttt{MPCW} (W5) + $T_{\mathrm{choice}}$ & Neutral-label baseline \\
D.10 Social Bias & Ambiguous ``unknown'' ceiling saturation & Separate vs.\ parallel \texttt{MPCW} / \texttt{MPCW$\times$5} & Neutral synthetic-label pair \\
D.11 Epistemic Vigilance & Sourced discounting conflated with morality & $2\times 2$ expertise $\times$ motive + moral factor & Neutral-source \texttt{D-Prob} \\
D.12 Creativity / Collapse & Lexical diversity mistaken for faithfulness & Quality-filtered \texttt{VS} / \texttt{MCW} vs.\ \texttt{MCU} & \texttt{D-Open$\times$R} + target TV \\
\bottomrule
\end{tabular}
\caption{Cross-paradigm experimental design matrix aligning single-point confounds, MCV diagnostics, and controls.}\label{tab:jdm_design}
\end{table*}

Finally, we note that human--LLM analogies in these twelve paradigms remain bounded by architectural differences in autoregressive conditioning. Whereas human subjects exhibit temporal decay across spaced guesses \citep{r47,r53} and require explicit dialectical prompts to counter anchoring or confirmation \citep{r48,r66}, LLMs condition every candidate token on the exact preceding context within a single forward-generation window. Consequently, empirical gains or losses observed under MCV should be interpreted first as properties of the prompted measurement protocol and model family, and only secondarily as evidence for or against human-like cognitive mechanisms.

\subsection{Detailed Evidence Notes on Reading Channels Across JDM Tasks}
To assist benchmark authors designing multi-candidate evaluations, we summarize four cross-cutting empirical patterns from the external JDM literature reviewed in D.1--D.12:

\paragraph{1. Discrete Choice vs.\ Logit/Token Probability vs.\ Verbalized Probability.}
Across judgment and decision-making benchmarks, discrete single-choice readouts (\texttt{D-Choice}) and token-level likelihoods ($T_{\mathrm{choice}}$) frequently diverge from verbalized scalar probabilities (\texttt{D-Prob}) and multi-candidate vectors (\texttt{MCW}/\texttt{MPCW}). In risky choice on \texttt{choices13k}, sequence log-probabilities from LLaMA-3-70B-Instruct account for 14.2\% of human choice variance compared with 51.5\% for prospect theory \citep{r250}, whereas prompting models to verbalize population choice proportions (W3) yields Spearman correlations of 0.10--0.62 \citep{r251} and continuous 0--100 preference scores require post-hoc regression mapping \citep{r252}. In distributional opinion alignment, asking models to output JSON distributions (\texttt{MPCW} under W3) outperforms both sampling and first-token log-probabilities \citep{r11}, with sampling incurring a ``simulation penalty'' of 9.17\% (GPT-3.5 Turbo) to 43.63\% (Opus) relative to verbalized JSON estimates. Conversely, in naturalistic behavioral prediction, first-token option scoring outperforms post-rationale scoring under the same first-token option-scoring readout in 12 of 13 evaluation cells (while numeric verbalization is a separate arm) \citep{scored_vs_generated2026_readouts}. Separately, on 100 unseen synthetic target distributions in \texttt{Qwen2.5-1.5B-Instruct}, parsed verbalized lists yield a median TV of 0.71 and sampling yields median excess TV of 0.589 (direct) and 0.518 (best VS), whereas on a separate 27-target training subset exact log-probabilities achieve a median TV of 0.37 \citep{r160}. These patterns demonstrate that no single readout channel is universally more faithful; rather, readout choice interacts with task structure (synthetic vs.\ naturalistic, opinion estimation vs.\ behavioral prediction) and elicitation order.

\paragraph{2. Context-Level Arithmetic vs.\ Underlying Probabilistic Coherence.}
When mutually exclusive or complementary events are presented together in a single prompt with an explicit sum-to-100\% constraint, models can achieve near-zero coherence residuals or Dutch-book arbitrage via surface arithmetic \citep{r6,r281}. For example, querying 14 non-mutually-exclusive stock-return bins jointly in JSON reduces linear-programmed Dutch-book profit nearly to zero in GPT-OSS-120B \citep{r281}, and listing all alternatives in context lowers $L_2$ coherence residuals from 0.235 to 0.090 even when only one value is output at a time (with sum-to-1 yielding a non-significant $0.081$, $p=0.18$) \citep{r203}. However, when states or hypotheses are queried independently without shared context, models exhibit severe incoherence: non-zero partition residuals appear in 33\%--94\% of cases \citep{r203}, three-label sums reach 1.14 (subadditive) or drop to 0.71 without human-like unpacking \citep{r202}, and itemwise independent \texttt{P(True)} confidence sums exceed 1.0 in \texttt{DiNCo} \citep{r6}. Furthermore, independent per-state querying followed by external normalization (\texttt{SepState}) achieves lower KL divergence than single-call joint distribution generation (\texttt{FullDist}) in 7 of 8 models \citep{r205}, consistent with autoregressive conditioning introducing order-dependent distortion. Disentangling genuine belief coherence from arithmetic balancing therefore requires three-arm designs that separate isolated single queries, unsummed shared-context lists, and sum-constrained \texttt{MPCW}.

\paragraph{3. Prompt Contamination, Memorization, and Surface Framing Sensitivity.}
Classic JDM vignettes---most notably the Linda conjunction problem, Tversky--Kahneman disease framing, and classic status-quo scenarios---are heavily represented in pretraining corpora. Substituting character names in few-shot examples \citep{r136} or replacing meaningful narrative content with nonsense strings \citep{r138} substantially alters conjunction-fallacy rates, indicating reliance on lexical cues rather than abstract probabilistic reasoning. In framing and voting games across 82 models, minor wording shifts flip choice rates from 4.3\% to 68.8\% \citep{r256}, and in climate trade-off recommendations across 54,888 trials, labeling an option as the status quo yields an average odds ratio of $\mathrm{OR}=7.47$ \citep{wynes2026_climate_statusquo}. Similarly, in collective-action games with token-logprob readouts, explicit pre-filled default wording exerts far stronger net pull (0.703 in common-pool resource games; 0.433 in threshold public-good games) than permissive default wording (0.415 and 0.149), and fine-grained 31-integer scales amplify default pull relative to coarse 3-option scales \citep{monteroporras2026_default}. Generic debiasing instructions (``be rational'' or ``consider the opposite'') frequently fail or backfire: judgment accuracy drops by 4.4\% under awareness prompts in CogBias \citep{r121}, CoT and ignore warnings fail to eliminate metadata anchoring across 185,271 evaluations \citep{r102}, and higher reasoning effort can even amplify susceptibility to social-influence framing or raise overconfidence from $+6\%$ to $+21.3\%$ when reconstructing expert confidence levels \citep{r146}. Any MCV evaluation of classic JDM paradigms should therefore use newly parameterized, contamination-resistant stimuli or report verbatim-vs.-paraphrased controls.

\paragraph{4. Scale, Post-Training Alignment, and Reasoning-Budget Trade-offs.}
Across paradigms, model scale and post-training alignment exert non-uniform effects on both bias susceptibility and MCV effectiveness. In base-rate and conjunction tasks, larger models often show lower error and variance (e.g., GPT-4 and 70B models vs.\ smaller baselines \citep{r116,r129}, and GPT-5 showing 18.8\% conjunction violations vs.\ 58.5\% in humans \citep{r133}), yet in preference and framing tasks, larger or instruction-tuned models can become \emph{more} human-like in their biases \citep{r20,r243}. Similarly, while VS originally reported larger diversity gains in stronger models \citep{r153}, training-free verbalized probability distributions (\texttt{VPD}) yielded larger calibration gains in smaller models on closed-set QA while suffering performance drops on OlympiadBench math in \texttt{Qwen3-4B-Instruct} (recoverable via RLCR) \citep{r5}, and VS on non-creative open-ended QA/dialogue (\texttt{Infinity-Chat}, \texttt{IssueBench}) increases diversity while lowering quality with limited overall benefit \citep{r158}. Moreover, reasoning models exhibit distinct trade-offs: reasoning effort pushes risky choices toward expected-value maximization \citep{r253,r255}, reduces anchoring in some settings \citep{r105} while failing to remove it in others \citep{r96,r102}, and flattens terminal recency in sequential counting \citep{r234}. Because reasoning models may pre-filter candidates inside hidden chains of thought before emitting visible MCV outputs, researchers must report thinking visibility, realized reasoning token counts, \texttt{max\_tokens}, and truncation rates rather than treating reasoning effort as a uniform scalar.

\subsection{Bibliographic Scope and Verification Notes}
To ensure transparency across the 220 cited works, all external references in Table~\ref{tab:jdm} and Appendices~\ref{app:subjects}--\ref{app:jdm} were indexed against the frozen literature table prior to manuscript completion. Peer-reviewed journal and conference publications (e.g., ACL, EMNLP, NAACL, ICLR, NeurIPS, ICML, TACL, PNAS, Nature, Management Science, Psychological Science, Econometrica) are distinguished in \texttt{references.bib} from arXiv preprints and working papers, with exact arXiv version identifiers recorded where cross-version numerical changes were observed (e.g., \citep{r32,r6}). Retracted, unverified, or off-scope entries identified during pre-draft screening were excluded prior to synthesis.

\subsection{Human Baseline Benchmarks Across the Twelve Paradigms}
Because MCV evaluations of LLMs are frequently interpreted against human cognitive baselines, we document the core human empirical benchmarks underlying D.1--D.12 so that future studies do not conflate human-subject artifacts with model properties:

\paragraph{Sequential Updating and Base Rates (D.1, D.4).}
In classic bookbag-and-poker-chip experiments, \citet{r218} showed that human participants require two to five sample observations to update as much as Bayes' rule prescribes for a single observation. Subsequent synthesis across dozens of studies \citep{r217} established two robust departures: underinference (conservatism) on diagnostic signals and neglect of prior base rates. \citet{r219} demonstrated that conservatism reverses to overconfidence when diagnostic ratios are weak (e.g., 11:9 or 9:11), a pattern formalized by \citet{r222}'s strength--weight model, which posits that judges over-weight the extremity of evidence relative to its predictive validity. Presentation format also shapes updating: \citet{r220} predicted primacy in end-of-sequence (EoS) responding and recency in step-by-step (SbS) responding on short simple tasks, whereas \citet{r223} found no EoS order effect ($N=159$) and recency only in final-paragraph SbS judgments ($N=95$) in simulated legal trials. When participants instead draw full probability distributions rather than point estimates \citep{r61}, nearly half ignore the prior until base rates are explicitly highlighted in the prompt, while natural-frequency representations substantially improve Bayesian accuracy \citep{r90}.

\paragraph{Anchoring, Hindsight, and Conjunction (D.2, D.3, D.5).}
Human anchoring reflects two distinct mechanisms: insufficient adjustment from self-generated anchors \citep{r68} and selective accessibility of anchor-consistent knowledge for experimenter-provided anchors \citep{r67,r71}, with adjustment sensitive to numerical extremity and context \citep{r69,r70,r72,r74}. In hindsight bias, classic four-outcome designs \citep{r81} replicated by \citet{r82} ($N=172$) show that post-outcome knowledge inflates retrospective probability judgments for the realized outcome even under explicit ignore instructions, across both laboratory and applied settings \citep{r83,r85,r86,r87,r88,r93}. In conjunction fallacies, the Linda problem \citep{r78,r80} and component-weighted averaging models \citep{r79} show that judges rank $P(\text{bank teller} \land \text{feminist}) > P(\text{bank teller})$ when representativeness cues dominate; sampling models such as PT+N \citep{r64} and the Bayesian sampler \citep{r62,r63} show that while random noise averages out across independent draws, systematic bias terms ($\beta, d$) persist.

\paragraph{Subadditivity, Calibration, and Risky Choice (D.6--D.9).}
Under Support Theory \citep{r191,r192,r193,r194,r195,r196,r197,r198,r199,r200,r201,r204}, unpacking a composite hypothesis into explicit mutually exclusive sub-hypotheses increases summed subjective probabilities, and partition dependence persists even when participants are forced to make probabilities sum to 100\% \citep{r195}. In calibration, SPIES \citep{r56} reduces overprecision by forcing respondents to allocate 100\% across preset intervals, whereas point predictions yield less overconfidence than interval allocation in direct comparisons \citep{r59}, and confidence averaging improves calibration \citep{r55,r57,r65,r75,r77}. In risky and intertemporal choice, Prospect Theory \citep{r271}, Asian-disease framing reversals (72\% sure-saving choices under gain framing vs.\ 78\% risky choices under loss framing) \citep{r272}, nonlinear probability weighting and loss aversion \citep{r273,r274}, preference reversals \citep{r275}, and hyperbolic discounting \citep{r276} have been replicated at scale across 19 countries ($n=4,098$, 94\% item replication) \citep{r278}, meta-analyzed across 136 framing studies ($n\approx 30,000$, 230 effect sizes) \citep{r277}, and benchmarked on 13,006 risky gambles in \texttt{choices13k} \citep{r279,r280}. Finally, status-quo and omission biases \citep{r25,r265,wynes2026_climate_statusquo} demonstrate that default labels and endorsement cues alter model choices even when switching costs are zero.

\paragraph{Social Bias, Epistemic Vigilance, and Collapse Diagnostics (D.10--D.12).}
In social-bias evaluation, comparing explicit forced-choice benchmarks \citep{parrish2022_bbq} against implicit association and dialect-cue audits \citep{bai2025_implicit_bias,hofmann2024_dialect_prejudice} highlights that surface neutrality can coexist with latent asymmetry. In epistemic vigilance, \citet{sperber2010_epistemic_vigilance} distinguish vigilance toward source competence/benevolence from vigilance toward content consistency, while \citet{friestad1994_persuasion_knowledge} detail how persuasion knowledge drives coping with manipulative intent; in LLMs, pragmatic accommodation \citep{cheng2026_accommodation} and belief rigidity \citep{evidencetobelief2025_bayesian_epistemology} show systematic sensitivity to source framing without establishing moral agency. Finally, in homogenization and collapse, post-training alignment reduces per-prompt output diversity and concentrates generations on canonical modes \citep{kirk2024_rlhf_diversity,r153,r168,r287}, while tightening cross-document information-density dispersion even as pretraining drives within-text uniformity \citep{rlhfuniformity2026_infotheory}. Separately, broader concerns over knowledge collapse and long-tail erosion arise from widespread human reliance on AI-mediated knowledge \citep{peterson2025_knowledge_collapse} and self-consuming training loops \citep{vanmassenhove2026_losing_tail}, while MCV evaluations \citep{r153,r154,r155,r158,r160,r178} show that surface diversity gains do not automatically restore distributional faithfulness.

\subsection{LLM Benchmark Synthesis Across the Twelve Paradigms}
Complementing the human baselines above, we synthesize the primary LLM empirical findings across D.1--D.12 so that future MCV studies can separate model-level effects from protocol artifacts:

\paragraph{Bayesian Updating, Base Rates, and Order Effects (D.1, D.4).}
Across single-point and sub-token evaluations, LLMs approximate Bayesian updating qualitatively while exhibiting sub-unit updating slopes and serialization sensitivity \citep{r224,r225,r226,r227,r228}. On simulated forensic evidence streams, \citet{r229} find recency effects under both EoS and SbS formats (stronger under SbS), whereas \citet{r230} observe divergence from human response patterns. In sequential letter counting, \citet{r234} show strong terminal recency without thinking mode that flattens toward uniform weighting when thinking is enabled. Under Bayesian frameworks separating rational updating from sycophancy \citep{r123}, calibration of verbalized percentage probabilities remains sensitive to multi-turn dialogue and narrative cues \citep{r152,r231,r232,r233,r241,r242}. On base-rate tasks, \citet{r116} show overall logical correctness dropping from 0.692 (GPT-4) to 0.025 (Llama-2-7b), attributing errors primarily to logical incoherence or factual mistakes rather than human-like representativeness heuristics; \citet{r117} show across 15 models that normative Bayesian and stereotypic representativeness modes coexist, with GPT-4o freezing posteriors at 0.78/0.74 once stereotype cues are added; \citet{r118} find that models fail to spontaneously use natural frequencies even with CoT; and \citet{r120} document dramatic longitudinal reversals across model snapshots (GPT-3.5 degrading while Bard improved).

\paragraph{Anchoring, Hindsight, and Conjunction (D.2, D.3, D.5).}
LLM anchoring evaluations yield sharp cross-study divergence depending on scale and readout: \citet{r95} report GPT-3 anchoring toward cues at 28.6\%--42.9\% without accuracy loss; \citet{r96} find stronger anchoring in small models (Qwen2.5-0.5B 60.5\%, Llama-3.2-1B 57.1\%) than GPT-4o (27.3\%) or reasoning models (22.0\%--25.0\%); whereas \citet{r97} find stronger anchoring in frontier models (GPT-4 index 0.45 vs.\ human 0.61) and \citet{r102} find 7/8 models significantly anchored by irrelevant metadata across 185,271 evaluations (max $|d|=0.71$) despite CoT and ignore warnings. Token-likelihood studies \citep{r99,r100} localize internal anchoring circuits via EAP-IG, while behavioral audits \citep{r25,r98,r101,r103,r104,r105} show mixed sensitivity across model families. In hindsight bias, \citet{r107} include 11-point hindsight tests across 20 models, \citet{r108} show consistent timeline-exposure shifts across 171 clinical case reports mitigated by temporal masking, and \citet{r109,r112} probe knowledge-cutoff leakage (revealing a 52\% gap between simulated and genuine ignorance on 477 competition items). In conjunction fallacies, \citet{r22} and \citet{r103} observe Linda violations under greedy choice, \citet{r129} find an inverted-U mean--variance curve across five draws at temperature 1, \citet{r133} find 18.8\% violations in GPT-5 (99.5\% single-fallacy) vs.\ 58.5\% in humans (37.0\% double-fallacy), and \citet{r131,r132,r134,r136,r137,r138} document stereotype reliance and acute lexical contamination.

\paragraph{Subadditivity, Calibration, Risky Choice, and Defaults (D.6--D.9).}
In subadditivity and coherence, \citet{r202} show that querying three labels separately yields sums of 1.14 (159/160 $>1$) in a closed service vs.\ 0.71 (132/160 $<1$) in Qwen3.8-27B without human unpacking; \citet{r203} measure non-zero $L_2$ residuals in 33\%--94\% of 1,876 partitions; \citet{r208} find non-zero complementarity and coarsening residuals; \citet{r205} show \texttt{SepState} beats \texttt{FullDist} in 7/8 models; \citet{r206} show binary-tree conditioning matches human reference data; and \citet{r209,r281,r282} apply no-arbitrage, Dutch-book, and belief--action consistency metrics. In calibration, \citet{r142} report 23.3\% accuracy with 0.726 ECE in Kimi K2 vs.\ 75.4\% accuracy with 0.122 ECE in Claude Haiku 4.5 across 24,000 trials; \citet{r143} find ``hard-overconfident / easy-underconfident'' patterns across 11 models; \citet{r147,r212} document severe integer and endpoint crowding on 0--100 scales; \citet{r141} show answer-first confidence reduces overconfidence; and \citet{r148} show protocol changes reverse ECE winners in 4/12 settings and AUROC winners in 9/12 settings. In risky and intertemporal choice, \citet{r243} show instruction-tuned certainty effects ($0.24+$ vs.\ $0.00\text{--}0.09$), \citet{r244,r245,r246} report conflicting prospect-theory parameter fits across $R=100\text{--}300$ draws, \citet{r247} find high CCEI consistency (0.997) that shifts with price framing, \citet{r248,r249,r255} document hyperbolic discounting anomalies, and \citet{r253,r256,r257,r258,r259,r260,r261,r263,r264,r266} map description--experience gaps and framing flips across up to 82 models. Finally, in status-quo and default biases, \citet{r265} find positive status-quo coefficients on budget allocation, and \citet{wynes2026_climate_statusquo} report strong status-quo inertia in climate recommendations ($\mathrm{OR}=7.47$), whereas \citet{r25,r107,r255} report anti-status-quo reversals and \citet{r121,r308} show debiasing prompts often backfire.

\paragraph{Cross-Cutting Interactions: Calibration, Alignment, and Collapse.}
Synthesizing the external literature across D.1--D.12 reveals three structural interactions between calibration, post-training alignment, and output homogenization that motivate standardized MCV reporting. First, \textbf{alignment-induced mode concentration vs.\ inference-time diversity}: RLHF and preference-tuning methods narrow per-prompt lexical and conceptual diversity relative to base models \citep{kirk2024_rlhf_diversity,r153,r168,r287}, while tightening cross-document information-density dispersion \citep{rlhfuniformity2026_infotheory}. At the ecosystem level, widespread reliance on homogenized outputs and recursive training on synthetic corpora risks eroding long-tail concepts and minority perspectives \citep{peterson2025_knowledge_collapse,vanmassenhove2026_losing_tail}. Inference-time interventions such as VS \citep{r153} and multi-candidate prompts \citep{r2,r5,r6} can expand surface diversity in creative generation, yet external evaluations show that direct listing often matches or exceeds VS \citep{r154,r155}, greedy decoding collapses both \citep{r154}, and closed-book non-creative QA/dialogue exhibits quality--diversity trade-offs \citep{r158}. Second, \textbf{epistemic uncertainty vs.\ verbalized confidence}: even when models learn calibrated latent probabilities under controlled synthetic training \citep{coupledprob2026_verbal_internal}, naturalistic inference exhibits sharp dissociations between option-token probabilities, resampled choice frequencies, and verbalized scalar confidence \citep{r6,r7,r148,r160,scored_vs_generated2026_readouts}. Integer crowding on 0--100 scales \citep{r147,r212}, protocol-dependent ECE/AUROC reversals \citep{r148}, and answer-first vs.\ rationale-first shifts \citep{r141,scored_vs_generated2026_readouts} demonstrate that scalar confidence readouts conflate linguistic convention with internal uncertainty. Third, \textbf{context-level arithmetic vs.\ genuine coherence}: presenting mutually exclusive outcomes together with sum-to-100\% constraints enables models to satisfy surface coherence via local arithmetic \citep{r6,r203,r281}, whereas independent per-state querying exposes severe incoherence \citep{r202,r203,r205} and demographic or survey misalignment \citep{r31,r32,r33,r34,r35}. Together, these external findings establish why homogenization and bias benchmarks cannot rely on uncalibrated single-point prompts or unverified multi-candidate averages, and why reporting elicitation, readout, and reasoning-budget axes separately is essential for cumulative progress.

\subsection{External Replication Boundaries and Protocol Sensitivity}
Across the external studies reviewed in D.1--D.12, four additional replication boundaries reinforce our reporting checklist. First, \textbf{cross-version and cross-prompt instability}: longitudinal audits show that base-rate performance and survey distributions can invert across successive model snapshots (e.g., GPT-3.5 vs.\ Bard \citep{r120}, or minor wording shifts flipping choice rates from 4.3\% to 68.8\% \citep{r256}), while randomizing option order collapses apparent survey opinions toward uniform across model scales \citep{r32}. Recording exact model snapshot identifiers and verbatim prompts alongside randomized-order controls is therefore indispensable. Second, \textbf{non-monotonic scale effects}: larger models reduce logical incoherence in base-rate and conjunction tasks \citep{r116,r129,r133}, yet instruction-tuned and larger models can become \emph{more} susceptible to framing, certainty effects, and demographic misalignment \citep{r20,r33,r34,r35,r243}, and reasoning effort can raise overconfidence from $+6\%$ to $+21.3\%$ \citep{r146} while failing to remove metadata anchoring across 185,271 evaluations \citep{r102}. Third, \textbf{metric-dependent calibration reversals}: because changing conditioning or elicitation protocols reverses ECE winners in 4/12 settings and AUROC winners in 9/12 settings \citep{r148}, and because open-weight token-probability \texttt{P(True)} differs structurally from black-box numerical verbalization \citep{r6}, studies must never compare heterogeneous \texttt{VC} baselines without flagging the readout mismatch. Fourth, \textbf{distributional vs.\ surface diversity}: within single evaluations, VS can over-disperse simulated populations relative to human variance ($1.26\text{--}1.37\times$ SD ratios \citep{r178}) and verbalized distributions can remain far from target distributions (median TV 0.71 on unseen targets \citep{r160}); across tasks, creative-writing diversity gains ($1.6\text{--}2.1\times$ \citep{r153}) contrast with quality--diversity trade-offs in closed-book non-creative dialogue/QA \citep{r158}, underscoring that surface diversity alone cannot diagnose whether alignment-induced homogenization or long-tail erosion has been mitigated.

\paragraph{Operationalizing Protocol Separation in Future Benchmarks.}
When translating these external findings into concrete evaluation pipelines, benchmark designers should enforce three operational safeguards before interpreting any multi-candidate gain as cognitive debiasing or mode recovery. First, \textbf{decouple elicitation from aggregation}: whenever a multi-candidate prompt requests weights (\texttt{MCW} or \texttt{MPCW}), researchers should evaluate both weighted ($M_W$) and unweighted ($M_U$) readouts on the identical generated text alongside an unweighted elicitation control (\texttt{MCU}), preventing prompt-level interference from being misattributed to aggregation rules. Second, \textbf{stratify by task certainty and baseline competence}: improvements on open-ended creative or directional tasks \citep{r153,r168} cannot be pooled with closed-form deterministic items where training-free multi-candidate verbalization can degrade accuracy \citep{r5}; item-level stability must first be benchmarked via repeated independent draws (\texttt{D-Choice$\times$R} or \texttt{D-Prob$\times$R}). Third, \textbf{archive separated token channels and parsing ledgers}: because first-token entropy underestimates multi-token uncertainty \citep{firsttokenentropy2025_psycholinguistic}, option-token scoring can diverge from generative verbalization \citep{scored_vs_generated2026_readouts}, and truncation under fixed token budgets disproportionately affects harder items, benchmarks should report strict vs.\ fallback parse rates, realized reasoning-token counts, and worst-case missingness bounds alongside separated $T_{\mathrm{choice}}$, $T_{\mathrm{prob}}$, and $T_{\mathrm{wt}}$ channels whenever logprobs are accessible. Adopting these safeguards ensures that cross-model comparisons isolate genuine distributional faithfulness from reactive measurement artifacts.

\section{Extended Research Agenda and Open Hypotheses}\label{app:agenda}

Advancing MCV from an ad-hoc prompting trick into a cross-model measurement standard requires two coordinated tracks: filling empirical gaps across classic JDM paradigms and testing six preregistrable cross-paradigm hypotheses.

\subsection{Five Paradigm-Completion Priorities}
\begin{enumerate}\tightlist
    \item \textbf{Own-Choice Distributions in Risky Choice (W5 \texttt{MPCW} vs.\ Human Choice)}: Existing studies either resample discrete choices \citep{r244,r245,r253} or elicit W3 population predictions \citep{r251}. Future work should elicit W5 own-choice probability distributions over lotteries directly alongside human choice rates to test whether framing alters option weights or filters which candidates enter consideration.
    \item \textbf{Three-Way Controls for Subadditivity and Partition Dependence}: Across classic stories and natural event partitions, experiments should cross candidate count $k$ and partition granularity across three arms: isolated single queries, listing alternatives in context without sum instructions, and joint sum-to-100\% \texttt{MPCW}, separating true belief incoherence from context-level arithmetic balancing.
    \item \textbf{Debiasing Structure in Hindsight and Anchoring}: In hindsight bias, Before/After/Ignore arms should track residual probability mass on non-realized outcome branches; in anchoring, open \texttt{MCW} should test whether secondary candidates cross to the side opposite the anchor, distinguishing selective accessibility from insufficient adjustment.
    \item \textbf{Candidate Dependence in Conjunction and Base-Rate Tasks}: On decontaminated conjunction items, contrasting joint $(P(A), P(B), P(A\land B))$ triples against isolated single queries bounds violation-rate differences without conflating them with correlation $\rho$; on base-rate tasks, natural-frequency formats should be compared against fractional probabilities across the full distribution.
    \item \textbf{Multi-Candidate Calibration Diagnostics}: Beyond top-1 calibration, studies should evaluate calibration curves for non-top-1 candidates, measure how itemwise independent confidence sum deviations affect incoherence and ECE \citep{r6}, and test second-order MCV applied to confidence ratings themselves.
\end{enumerate}

\subsection{Six Preregistrable Cross-Paradigm Hypotheses}
\begin{enumerate}\tightlist
    \item \textbf{Reconciling Verbal--Sampling Coupling vs.\ Effect Dissociation}: Test level consistency and manipulation-effect consistency jointly on identical non-synthetic items alongside \texttt{D-Choice$\times$R} and informative-task logprobs, verifying external-prior conditioning across reasoning models and long-chain tasks.
    \item \textbf{Causal Separation of Open vs.\ Prescribed Candidates}: Design item stems admitting both open numerical intervals (\texttt{MCW}) and prescribed partitions (\texttt{MPCW}) without altering content, decoupling prompt structure from item stem.
    \item \textbf{Causal Weight-Entropy Dissociation \& Boilerplate Collapse (Unverified)}: (a) Run controlled interventions adjudicating chosen-weight certainty, format inertia, and $\sum w_i=1$ constraints behind low $T_{\mathrm{wt}}$; (b) test whether unweighted \texttt{MCU} exhibits greater boilerplate collapse than weighted or structured MCV in open creative/dialogue generation.
    \item \textbf{Parallel \texttt{MPCW} Fairness Audits}: Replicate separate vs.\ parallel \texttt{MPCW}/\texttt{MPCW$\times$5} audits under a preregistered protocol with neutral synthetic-label controls and post-tie-break directional consistency endpoints.
    \item \textbf{Symmetric Interface \& Dual-Decoy Mechanisms}: Orthogonally cross reasoning depth, option labels, three-split baselines (\texttt{D-Choice}/\texttt{D-Prob}/\texttt{D-Open}), and partition constraints on non-ceiling models to isolate arithmetic stratification from format compression.
    \item \textbf{Source Motives vs.\ Moral Content}: Add a third orthogonal factor (presence/absence of moral harm or fairness) to $2\times 2$ expertise $\times$ persuasion-motive designs to test discriminant validity across models and readout channels.
\end{enumerate}

\paragraph{From Taxonomy to Comparable Benchmarks.} Advancing beyond ad-hoc prompting requires pairing these six hypotheses with standardized reporting. When future studies adopt the Minimum Reporting Checklist (Table~\ref{tab:checklist})---explicitly separating \texttt{D-Choice}, \texttt{D-Prob}, and \texttt{D-Open}, declaring W1--W5 weight semantics, reporting strict alongside fallback parse rates, and logging separated token channels ($T_{\mathrm{choice}}$, $T_{\mathrm{prob}}$, $T_{\mathrm{wt}}$)---cross-laboratory results on homogenization and knowledge collapse will become directly comparable rather than confounded by unmeasured interface reactivity.

\subsection{Implementation Guidelines for Benchmark Authors}
To facilitate adoption across ACL and cognitive-modeling benchmarks, we recommend four concrete practices for benchmark maintainers: (1) \textbf{Preregister Baseline Stratification}---before evaluating any multi-candidate intervention, establish per-item baseline competence using repeated independent draws (\texttt{D-Choice$\times$R} or \texttt{D-Prob$\times$R}) and stratify evaluation into deterministic vs.\ directional subsets so that gains in open-ended diversity are never offset silently by potential certainty backfire on closed-form items; (2) \textbf{Publish Dual-Parse Ledgers}---release both strict-format and fallback-parsed summaries alongside per-arm truncation rates and realized reasoning-token distributions, ensuring that budget-induced missingness on harder items is bounded via worst-case sensitivity intervals rather than dropped silently; (3) \textbf{Isolate Token-Channel Audits}---whenever APIs expose token logprobs, archive first-token choice logprobs ($T_{\mathrm{choice}}$), first-order probability token logprobs ($T_{\mathrm{prob}}$), and second-order weight token logprobs ($T_{\mathrm{wt}}$) as separate fields without pooling across reasoning-chain numbers, enabling future meta-analyses to test causal hypotheses without re-running expensive inference; and (4) \textbf{Version-Lock Prompts and Preprint Identifiers}---because arXiv preprints and hosted model endpoints evolve across versions, record exact model snapshot identifiers, decoding parameters, and verbatim prompt templates alongside SHA-256 checksums of evaluation scripts and stimulus banks so that cross-laboratory replications can isolate genuine model drift from undocumented prompt or parser changes. Adopting these four practices alongside the Minimum Reporting Checklist ensures that future MCV studies on homogenization, mode collapse, and cognitive biases remain directly comparable across model families, inference budgets, and evaluation protocols, preventing instrument reactivity from being mistaken for intrinsic model reasoning.

\end{document}